\documentclass[letterpaper]{article}
\usepackage[ccby]{aaai2027}
\usepackage[hyphens]{url}
\usepackage{graphicx}
\usepackage{natbib}
\usepackage{caption}
\usepackage{xcolor}
\usepackage{amsmath,amssymb,amsfonts}
\usepackage{amsthm}
\usepackage{booktabs}
\usepackage{algorithm}
\usepackage{algorithmic}

\usepackage{newfloat}
\usepackage{listings}
\usepackage{pgfplots}
\pgfplotsset{compat=1.18}
\usepgfplotslibrary{statistics,groupplots}
\tikzset{ob/.style={fill=blue!35, draw=blue!60!black, solid, mark=*, mark options={scale=0.25,fill=blue!60!black}}}
\tikzset{sc/.style={fill=red!30, draw=red!60!black, solid, mark=*, mark options={scale=0.25,fill=red!60!black}}}
\tikzset{nl/.style={font=\tiny, text=black}}
\tikzset{ml/.style={anchor=west, font=\tiny, inner sep=1pt, fill=white, fill opacity=0.85, text opacity=1}}
\tikzset{mlL/.style={anchor=east, font=\tiny, inner sep=1pt, fill=white, fill opacity=0.85, text opacity=1}}
\tikzset{ttl/.style={anchor=north west, font=\small\itshape, inner sep=2pt, fill=white, fill opacity=0.85, text opacity=1}}
\tikzset{bxfill/.style={fill=orange!30, draw=orange!65!black, solid, mark=*, mark options={scale=0.4,fill=orange!65!black}}}
\tikzset{nlab/.style={font=\scriptsize}, mlab/.style={anchor=west,font=\tiny,text=orange!50!black}}
\AtBeginDocument{\setcitestyle{aysep={ }}}

\newcommand{\R}{\mathbb{R}}
\newcommand{\logdet}{\operatorname{logdet}}

\newtheorem{proposition}{Proposition}
\newtheorem{theorem}{Theorem}
\newtheorem{remark}{Remark}
\newtheorem{corollary}{Corollary}

\title{Certifiably Optimal D-Optimal Design via Submodular Branch-and-Bound}
\author{Ho-Yin Mak}
\affiliations{Sa\"{i}d Business School, University of Oxford, United Kingdom\\ho-yin.mak@sbs.ox.ac.uk}

\begin{document}
\maketitle

\begin{abstract}
The D-optimality criterion, i.e., maximizing the log-determinant of Fisher information, is a common objective in experimental design. Because the objective function is monotone and submodular, the greedy heuristic usually performs well under a cardinality constraint. However, acquisition problems in practice often involve generalizations (e.g., heterogeneous costs, per-stratum quotas, fixed acquisition costs, and worst-group objectives) that weaken the greedy heuristic's guarantees, which motivates us to quantify its optimality gap. We propose an exact branch-and-bound framework that tackles these general variants. At each branch-and-bound node, submodularity upper-bounds every
completion by an additive surrogate of marginal gains. Maximizing this surrogate then gives
closed-form bounds for cardinality, knapsack, and partition-matroid constraints and extends
to non-monotone cost and maximin objectives. Computing the additive bound is accelerated through a threaded implementation that exploits efficient Sherman--Morrison rank-one updates of the matrix inverse. 
From our computational experiments, greedy performs close to optimal under cardinality constraints, but can be outperformed by our exact solution by up to $51\%$ under other problem variants. Our method certifies these optimality gaps and runs
$10^2$--$10^6\times$ faster than a general-purpose mixed-integer semidefinite solver under cardinality and knapsack variants.
Case studies on Intel Berkeley and California Housing show measurable downstream benefits, including $15.5\%$ lower RMSE than greedy (California Housing ridge regression) under maximin knapsack.
\end{abstract}

\begin{links}
\def\UrlBreaks{}\def\UrlBigBreaks{}%
\par\textbf{Code} --- \url{https://github.com/makho06/}\allowbreak\url{certifiable-d-optimal-design}
\end{links}

\section{Introduction}
Optimal experimental design selects which (of $p$ candidate) experiments to run, under cost and budget
considerations, so as to estimate unknown parameters (for $d$ features) as accurately as possible
\cite{pukelsheim2006,atkinson2007}. For a linear model $y = a^\top \theta + e$,
observing a set $S$ of design points yields the Fisher information matrix
$M(S) = \varepsilon I + \sum_{i\in S} a_i a_i^\top/\sigma_i^2$, and \emph{D-optimality}
selects the set $S$ that maximizes $\logdet M(S)$, equivalently minimizing the volume of the
confidence ellipsoid. An equivalent problem arises in Bayesian experimental design with linear models, i.e., selecting the unlabeled points whose labels, once obtained,
most reduce
parameter uncertainty \cite{yu2006,sener2018}, and in \emph{optimal sensor placement} for
spatial-field models \cite{krause2008,joshi2009}.

Because the objective $\logdet M(S)$ is a monotone submodular function of $S$, the greedy heuristic enjoys
the classical $(1-1/e)$ guarantee under a cardinality constraint $|S|\le k$
\cite{nemhauser1978}, and its empirical performance is typically so close to optimal that
exact methods are seldom considered. However, acquisition problems in practice often involve additional constraints or objectives. In these cases, it is important both to identify a (close to) optimal design and to certify its optimality.  We consider the following generalizations:
\begin{itemize}
\item \textbf{Budgets.} With heterogeneous acquisition costs, the cardinality constraint
is replaced by a knapsack budget $\sum_{i\in S} c_i \le B$, under which the basic greedy algorithm
no longer has an approximation guarantee.
\item \textbf{Group-based quotas.} Deployments in practice often cap the number of selections
per stratum, e.g., at most $r_c$ sensors per geographic region, or per experimental batch,
laboratory, or demographic group. The feasible region becomes a \emph{partition matroid},
under which the greedy guarantee weakens to $1/2$ \cite{fisher1978}.
\item \textbf{Fixed acquisition costs.} As an unconstrained alternative to a hard
cardinality or knapsack limit, the objective $f(S)-\sum_{i\in S}c_i$ trades information
against the acquisition cost directly. As the objective becomes non-monotone, the standard
greedy guarantee no longer applies.
\item \textbf{Worst-group robustness.} A design that is good on average can be poor for
individual regions, subpopulations, or parameter subsets. We adopt the standardized maximin criterion
\cite{dette1997,wong1992}, $\max_S \min_g \det M_g(S)^{1/d_g}$, i.e.,  the Fisher-information
counterpart of worst-group learning objectives \cite{diana2021,martinez2020}. This involves maximizing a minimum
of submodular functions, which is no longer submodular.
\end{itemize}
\vspace{-\topsep}

Our numerical experiments show that the optimality gap of the greedy heuristic can be as large as $25\%$
(basic greedy under knapsack budgets), $23\%$ (under fixed costs), and $51\%$
(under matroid constraints and a maximin objective). In these cases,
exact optimization can offer valuable improvements. Unfortunately, generic exact alternatives do
not scale well: mixed-integer semidefinite (MISDP) solvers such as SCIP-SDP \cite{gally2018} can encode
the cardinality, knapsack, and maximin variants through a determinant-root reformulation, but time out on most of our larger instances ($p,d=60$--$80$).
Recent exact solvers for submodular knapsack problems
\cite{hao2025,muench2025} address a single constraint family with a monotone objective.

We develop a D-optimal solver framework that unifies and extends this line
of work: a single branch-and-bound
(B\&B) principle that covers the cardinality, knapsack, and partition-matroid constraint
families and monotone, non-monotone, and maximin objective variants. Our approach combines feasibility-aware bounds derived from submodularity with a threaded
implementation that accelerates marginal updates for the $\logdet$ objective. It provides
optimality certificates that diagnose when the greedy heuristic underperforms, and improves
downstream learning outcomes.

\textbf{Contributions.}
(1) We present a \emph{submodular B\&B} framework in which every node maximizes
an additive surrogate, i.e.,  the sum of marginal gains, over (a relaxation
of) the residual feasible family, which yields a valid upper bound by submodularity. The maximization has a closed-form solution in the three constraint
families: top-$k$ selection (cardinality), fractional knapsack (budget), and per-stratum
top-$r_c$ selection (matroid). The same principle extends to non-monotone or maximin
objectives.
(2) Computing the additive bound is accelerated by \emph{threading} the information-matrix inverse down the B\&B tree via Sherman--Morrison updates, so that each node update costs $O(d^2+pd)$ per objective group rather than $O(d^3+pd^2)$ for refactorization.
(3) Our approach shows substantial improvement over a general-purpose MISDP solver: it solves 94 of 100 synthetic (Card), (Knap), and (Maximin) instances within $500$\,s, compared with a strict subset of 31 for SCIP-SDP. Our solver also solves cardinality and knapsack instances $10^2$--$10^6\times$ faster than SCIP-SDP.
(4) Compared with the greedy heuristic, which recorded optimality gaps of up to $51\%$ (maximin--matroid), $2.3\%$ (plain matroid), and $25\%$ (knapsack, basic greedy) on synthetic instances, our solver certifies the optimum.
(5) Using real datasets (Intel Berkeley and California Housing), we find that designs produced by our solver lead to improved downstream predictive performances based on ridge and logistic regression. 

\section{Related Work}
\textbf{Submodular maximization and active learning.} D-optimal experimental design is a well-known submodular maximization problem \cite{nemhauser1978,krause2014}. The standard greedy
heuristic and its lazy variants \cite{minoux1978,leskovec2007} are the prevailing approach in
practice. The $(1-1/e)$ guarantee can be restored under a knapsack constraint by partial
enumeration \cite{sviridenko2004}, and under matroid constraints by the continuous greedy
algorithm on the multilinear relaxation with pipage or swap rounding \cite{calinescu2011}, with
the caveat that each iteration of the latter requires evaluating the multilinear extension. In the case of a $\logdet$ function (under the D-optimal criterion), the extension does not have a closed form, so this would require Monte-Carlo estimates.

\textbf{Exact submodular maximization.} Earlier exact approaches include data-correcting methods \cite{goldengorin1999}. More recently, \citet{uematsu2020} developed a branch-and-cut method based on marginal-gain bounds for cardinality-constrained submodular maximization. Two recent papers consider knapsack constraints \cite{hao2025,muench2025} and propose a fractional-knapsack bound over marginal
gains. While their additive bound for knapsack instances coincides with ours, our paper generalizes this bounding approach in a feasibility-aware framework with cardinality and matroid
constraints, non-monotone and maximin objectives, and a threaded $\logdet$ implementation.

\textbf{Exact experimental design.} Exact D-optimal design has been formulated as mixed-integer
second-order cone \cite{sagnol2015} and mixed-integer semidefinite programs
\cite{gally2018}. As opposed to solving a conic relaxation at each B\&B node as in these papers (and our MISDP comparator), our approach uses a submodularity-inspired additive bound that is available in closed form for each of the constraint families, which yields substantial speedup and empirical scalability in practice.

\textbf{Robust and maximin design.} Standardized maximin designs
\cite{dette1997,wong1992} maximize worst-case normalized efficiency over models or parameter
subsets and are closely related to worst-group objectives studied in fair learning
\cite{diana2021,martinez2020}.

\section{Problem Setup}
Let $N=\{1,\dots,p\}$ be the (ground) set of candidate experiments. Each experiment $i \in N$ is associated with a feature vector
$a_i\in\R^d$ and a noise variance $\sigma_i^2$. With prior precision $\varepsilon I$ (we set $\varepsilon=1$
throughout, and $\sigma_i^2=1$ except in the GLM experiments; see Remark~\ref{rem:glm}), a design (subset of selected experiments)
$S\subseteq N$ yields the Fisher information matrix
\begin{equation}
M(S) = \varepsilon I + \sum_{i\in S} \tfrac{1}{\sigma_i^2} a_i a_i^\top.
\label{eq:info}
\end{equation}
The D-optimal design objective is to maximize $f(S)=\logdet M(S)$, the value of which is finite for all $S$ since
$M(S)\succ0$. We consider the following settings:
\begin{align}
\text{(Card)}\quad & \max_S f(S) \;\text{s.t.}\; |S|\le k,\\
\text{(Knap)}\quad & \max_S f(S) \;\text{s.t.}\; \textstyle\sum_{i\in S} c_i \le B,\\
\text{(Mat)}\quad  & \max_S f(S) \;\text{s.t.}\; |S\cap N_c|\le r_c \;\;\forall c,\\
\text{(Cost)}\quad & \max_{S\subseteq N} f(S)-\textstyle\sum_{i\in S} c_i,
\end{align}
where in (Mat) the feasible region is a \emph{partition matroid}, i.e., the ground set is partitioned into strata $N=N_1\cup\dots\cup N_C$, and each stratum $c$ is constrained by a cap $r_c$. The (Cost)
case considers an acquisition cost $c_i$ in the objective instead of a hard capacity constraint. 

Furthermore, we consider a maximin criterion. Let $G$ be a set of
groups, e.g., coordinate blocks (parameter subsets), spatial regions (field reconstruction at a
cluster of locations, $W_g=[a_i^\top]_{i\in g}$), or externally defined strata. Each group $g \in G$
observes a projected set of features $a_i^{(g)}=W_g a_i\in\R^{d_g}$ of dimension $d_g$, with information matrix
$M_g(S)=\varepsilon I+\sum_{i\in S} a_i^{(g)} a_i^{(g)\top}/\sigma_i^2$, and objective component
$f_g(S)=\logdet M_g(S)$. We maximize the
worst-group (normalized) objective $F_{\rm mm}(S)=\min_{g\in G}w_g\logdet M_g(S)$ with
$w_g=1/d_g$:\footnote{Equivalent to the standardized (D-efficiency) criterion
$\max_{S\in\mathcal{F}}\min_{g\in G}\det M_g(S)^{1/d_g}$.}
\begin{align}
\text{(Maximin)}\quad & \max_S F_{\rm mm}(S) \;\text{s.t.}\; S\in\mathcal{F},
\end{align}
where $\mathcal{F}$ is any of the cardinality, knapsack, or partition-matroid families. The
objective groups and the matroid strata are not necessarily related. In the
maximin--matroid combination where both are present, they may coincide (e.g., quotas per protected group) or differ depending on the specific problem instance.

\textbf{Set-function structure.} A set function $h:2^N\to\mathbb{R}$ is submodular if for all
$A\subseteq B\subseteq N$ and $j\notin B$,
$h(A\cup\{j\})-h(A)\ge h(B\cup\{j\})-h(B)$.

\begin{proposition}[Log-det submodularity]\label{prop:logdet}
The D-optimal objective $f(S)=\logdet M(S)$ is monotone (increasing) and submodular.
\end{proposition}
\begin{proof}
By the matrix determinant lemma, the gain of adding $j$ to $S$ is
\begin{equation}
\Delta_j(S) = f(S\cup\{j\})-f(S) = \log\!\big(1 + q_j(S)\big),
\label{eq:marg}
\end{equation}
with $q_j(S)=a_j^\top M(S)^{-1} a_j/\sigma_j^2$.\footnote{In the (Cost) variant, write the objective as
$h(S)=f(S)-\sum_{i\in S}c_i$, and the net marginal is
$\Delta_j^h(S)=\Delta_j(S)-c_j$.}
 If $A\subseteq B$ then
$M(A)\preceq M(B)$, hence $M(B)^{-1}\preceq M(A)^{-1}$, so $q_j(B)\le q_j(A)$ and
$\Delta_j(B)\le\Delta_j(A)$. Monotonicity follows from $q_j(S)\ge0$.
\end{proof}
\begin{remark}[Extension to generalized linear models (GLMs)]\label{rem:glm}
The proof above only requires that $M(S)$ accumulate a fixed nonnegative rank-one term
$a_ia_i^\top/\sigma_i^2$ per selected candidate. One could replace $1/\sigma_i^2$ with a GLM's local Fisher weight evaluated at a pilot parameter estimate. This would not affect the proof, and the subsequent results in Section~\ref{sec:branch} remain valid. This extends our approach to the standard locally optimal design for GLMs
\cite[e.g.,][]{ford1992,atkinsonwoods2015}. See Appendix~\ref{app:glm} for details, including how
to construct weights for logistic regression.
\end{remark}

\begin{proposition}[Maximin structure]
If every $f_g$ is monotone, then $F_{\rm mm}(S)=\min_g w_g f_g(S)$ is monotone, but not submodular
in general \cite[e.g., ][Sec.~2.1]{bach2013}.
\end{proposition}

\section{Submodular Branch-and-Bound} \label{sec:branch}
Let $f:2^N\to\mathbb{R}$ be submodular and $\mathcal{F}\subseteq 2^N$ a feasible family. We
branch on fixing inclusion/exclusion of experiments: a node is indexed by $(A,U)$, where $A$ is the set
fixed in, $U\subseteq N\setminus A$ is undecided, and $N\setminus A\setminus U$ is fixed out. Instead of solving a continuous relaxation at each node, we compute a closed-form additive bound that holds under submodularity. 
\begin{proposition}[Additive upper bound]\label{prop:additive}
At a node $(A,U)$, every completion $T\subseteq U$ satisfies
\begin{equation}
f(A\cup T)\le f(A)+\sum_{j\in T}\Delta_j(A). \label{eq:additive}
\end{equation}
\end{proposition}
\begin{proof}
Immediate from the definition of submodularity.
\end{proof}

At a B\&B node $(A,U)$, the right-hand side of \eqref{eq:additive} serves as a surrogate for the original objective to be maximized over feasible completions $T\subseteq U$ to yield a valid upper bound. Maximization of this additive surrogate can be done in closed form for each variant:
\begin{itemize}
\item \textbf{Card:} sort the free elements by their marginals, and select (up to) $k-|A|$ largest ones. With
$m=\min\{k-|A|,|U|\}$,
$\mathrm{UB}=f(A)+\sum_{\ell=1}^{m}\Delta_{(\ell)}(A)$.
\item \textbf{Knap:} take the fractional-knapsack value,
$\mathrm{UB}=f(A)+\textsc{FracKnap}\big(\{\Delta_j(A)\},\{c_j\},B-\textstyle\sum_{i\in A}c_i\big)$,
with items sorted by $\Delta_j/c_j$.
\item \textbf{Mat:} sort the free elements by their marginals, and add the largest ones to fill each stratum's remaining budget. With
residual caps $r_c'=r_c-|A\cap N_c|$ and
$m_c=\min\{r_c',|U\cap N_c|\}$,
\begin{equation}
\mathrm{UB}=f(A)+\sum_{c}\;\sum_{\ell=1}^{m_c}\Delta_{(\ell)}^{(c)}(A),
\label{eq:matbound}
\end{equation}
where $\Delta_{(\ell)}^{(c)}(A)$ is the $\ell$-th largest marginal among free elements of
stratum $c$.
\item \textbf{Cost:} with acquisition costs in place of a cardinality constraint, include every
positive net marginal (optionally, with an additional cap $|S|\le k$, include only the $k-|A|$ largest),
$\mathrm{UB}=h(A)+\sum_{j\in U}\max\{\Delta_j(A)-c_j,\,0\}$.
\end{itemize}

\begin{proposition}[Exactness of the matroid bound]\label{prop:matroid-bound}
At a node $(A,U)$ of the (Mat) variant,
\[
\begin{aligned}
&\sum_{c}\sum_{\ell=1}^{m_c}\Delta_{(\ell)}^{(c)}(A)\\[-1pt]
&\;\;=\max\Big\{\textstyle\sum_{j\in T}\Delta_j(A) : T\subseteq U,\ A\cup T\ \text{feasible}\Big\}.
\end{aligned}
\]
\end{proposition}
\begin{proof}
The feasible completions are the independent sets of the contraction of the partition matroid
by $A$, restricted to $U$ -- itself a partition matroid with caps $r_c'$. Since a nonnegative linear
function over a matroid is maximized by greedy selection \cite{edmonds1971},  it is optimal to select the $m_c$ largest available weights within each stratum $c$.
\end{proof}

Recall that the maximin objective is the minimum of a set of submodular functions. Our framework handles this by keeping track of the additive bound for each group individually. 
\begin{proposition}[Maximin upper bound]\label{prop:maximin-bound}
Let $F_{\rm mm}(S)=\min_g w_g f_g(S)$ with each $f_g$ submodular, and let $\mathcal{R}(A)$ be any
relaxation of the feasible completions below node $A$. Define
$U_g(A)=w_g f_g(A)+\max_{T\in\mathcal{R}(A)}\sum_{j\in T}w_g\Delta_j^{(g)}(A)$. Then every
feasible completion $T$ satisfies $F_{\rm mm}(A\cup T)\le \min_g U_g(A)$.
\end{proposition}
\begin{proof}
For each $g$, the additive bound gives $w_g f_g(A\cup T)\le U_g(A)$ since
$T\in\mathcal{R}(A)$. Taking the minimum over groups preserves the inequality.
\end{proof}
By setting $\mathcal{R}(A)$ appropriately for the cardinality, fractional-knapsack, or per-stratum
relaxations, the maximin objective can be paired with each constraint variant in this framework.

\textbf{Branching.} We branch on the free element with the largest current marginal (\emph{of the currently binding (worst) group} for maximin) among free
elements whose inclusion keeps the node feasible. 

Submodularity also permits a lazy implementation: if a descendant node has forced set
$A'\supseteq A$, then $\Delta_j(A')\le\Delta_j(A)$ for every free $j$, so a marginal computed
at an ancestor remains a valid (but weaker) upper bound and can be inherited without recomputation, in the
spirit of \citet{minoux1978}. We find that a lazy implementation is not beneficial for our problem, since the saved marginal computations are outweighed by the weaker bounds. This is especially so because the Sherman--Morrison threading (see below) enables updating the additive bound at low cost. 

\textbf{Threading.} At each node, computing $M(S)^{-1}$ and all marginals from scratch costs $O(d^3+pd^2)$.
Instead, at each \emph{open} branch (forcing $j$ in), we perform a rank-one update from the parent node:
\begin{align}
M(A\cup\{j\})^{-1} &= M(A)^{-1} - \frac{M(A)^{-1} a_j\, a_j^\top M(A)^{-1}}{\sigma_j^2 + a_j^\top M(A)^{-1} a_j},
\label{eq:sm}\\
\Delta_\ell(A\cup\{j\}) &= \log\!\big(1+ a_\ell^\top M(A\cup\{j\})^{-1} a_\ell/\sigma_\ell^2\big),
\label{eq:gain}
\end{align}
for $\ell\in U\setminus\{j\}$, where \eqref{eq:sm} is the Sherman--Morrison formula. For a
\emph{close} branch, the state is inherited from the parent node. For maximin objectives, this threading procedure is conducted for each group individually. 

\begin{proposition}[Threaded update complexity]\label{prop:thread-complexity}
Along an open branch $A\to A\cup\{j\}$, the inverse, node value, and all remaining
marginals update in $O(d^2+pd)$ for one objective group. For maximin, the cost is
$O(\sum_{g\in G}(d_g^2+pd_g))$, or $O(|G|(d^2+pd))$ when all groups have dimension $d$.
\end{proposition}
\begin{proof}
For each group, the Sherman--Morrison update \eqref{eq:sm} costs $O(d_g^2)$, including
$u=M(A)^{-1}a_j$. Substituting \eqref{eq:sm} into \eqref{eq:gain} gives
$q_\ell(A\cup\{j\})=q_\ell(A)-(a_\ell^\top u)^2/\big(\sigma_\ell^2(\sigma_j^2+a_j^\top u)\big)$, so each
free candidate's marginal costs one $d_g$-dimensional inner product, totaling $O(pd_g)$. Summing over groups gives the stated bounds.
\end{proof}

\begin{algorithm}[t]
\caption{Threaded submodular B\&B}
\label{alg:thread}
\small
\begin{algorithmic}[1]
\STATE \textbf{State:} $A$, undecided set $U$, matrix inverse(s), current objective
$v(A)$ (for given variant), log-det marginals, residual budget/caps
\STATE Update incumbent if $v(A)>$ best
\STATE $\mathrm{UB}\leftarrow\textsc{Bound}(A,U)$;\ \ \textbf{if}
$\mathrm{UB}\le$ best \textbf{prune node}
\STATE Pick a \emph{feasible} $j\in U$ (largest marginal; binding group under maximin)
\STATE \textbf{Open:} update the matrix state, marginals, and $v(A\cup\{j\})$ via
\eqref{eq:sm}--\eqref{eq:gain}; recurse on $A\cup\{j\}$
\STATE \textbf{Close:} recurse on $A$ with $U\setminus\{j\}$ (state inherited)
\end{algorithmic}
\end{algorithm}

\begin{theorem}[Correctness]\label{thm:correctness}
The B\&B algorithm (Algorithm~\ref{alg:thread}) terminates at a global optimal solution.
\end{theorem}
\begin{proof}
For (Card) and (Mat), the displayed bounds maximize the additive surrogate over all
feasible completions. For (Knap), fractional knapsack maximizes it over a relaxation. For
(Cost), including every positive net marginal is optimal under the unconstrained submodular objective. For maximin, Proposition~\ref{prop:maximin-bound} provides a valid bound. Thus every \textsc{Bound} value dominates every descendant's variant objective
$v$. Open/close branching partitions all feasible completions, so pruning cannot remove an
improving design. The feasible region is finite, and the algorithm therefore terminates in finite steps with a global optimum.
\end{proof}

\section{Baseline Comparisons}
\textbf{(i) Greedy.} For (Card), (Mat), and (Maximin), our first baseline comparison is the standard greedy heuristic, which enjoys the $(1-1/e)$ guarantee under (Card) \cite{nemhauser1978},
 the $1/2$ guarantee under (Mat) \cite{fisher1978}, but no guarantee under (Maximin).
For (Cost), greedy adds the candidate with the largest positive net marginal
$\Delta_j(S)-c_j$ and stops when no positive net marginal remains.
For (Knap), we evaluate four variants of the greedy heuristic: \emph{basic} (picking in decreasing order of $\Delta_j$, which has no performance guarantee);
\emph{ratio} (picking in decreasing order of $\Delta_j/c_j$, which has no performance guarantee); \emph{modified} (the better between ratio and
selecting the single best feasible element, which has a $1-1/\sqrt{e}$ guarantee \cite{khuller1999,krause2005,lin2010}); and
\emph{enum3} (best ratio-completion over all seed sets $|T|\le3$
\cite{sviridenko2004} requiring $O(p^3)$ completions), with a $(1-1/e)$ guarantee.

\textbf{(ii) MISDP (SCIP-SDP).} Denote the design indicator variables as $z\in\{0,1\}^p$ and let
$M(z)=\varepsilon I+\sum_i z_i a_ia_i^\top/\sigma_i^2$. 
Following \citet{sagnol2015}, the D-optimal design problem can be written as
\begin{equation}
\begin{aligned}
&\max_{z,\,s,\,L}\ \ s \quad\text{s.t.}\quad
\begin{bmatrix} M(z) & L\\ L^\top & \operatorname{Diag}(L)\end{bmatrix}\succeq 0,\\
&\quad L\ \text{lower-triangular},\quad
s \le \big(\textstyle\prod\nolimits_{i=1}^d L_{ii}\big)^{1/d},
\end{aligned}
\label{eq:misdp}
\end{equation}
plus the appropriate (linear) budget constraints for (Card), (Knap), and (Mat).
For the maximin variant, we introduce one determinant-root block per group associated with an epigraph variable
$\tau\le\big(\prod_i (L_g)_{ii}\big)^{1/d_g}$ for each $g$. 

\textbf{(iii) Convex relaxation + rounding.} Relaxing the integer constraints to $z\in[0,1]^p$ in the MISDP yields a continuous convex problem
$\max\{\logdet M(z) : z\in[0,1]^p,\ \sum_i c_iz_i\le B\}$ for (Knap) \cite{joshi2009}. This can be solved by the Frank--Wolfe algorithm, with the resulting $z$ variables rounded to a feasible integer design. We evaluate it on the knapsack family, where no greedy variant
works reliably (see claim C3 in the next section).

\section{Synthetic Experiments}\label{sec:synthetic}
\textbf{Synthetic instances.} Each instance is constructed with a given number (from $p{=}18$--$30$, $d{=}8$--$12$ to
$p{=}60$--$80$, $d{=}60$--$80$) of candidate experiments, with randomly generated features $a_i\in\R^d$ with unit noise, and costs $c_i$ set to a fraction ($0.5$, or $1.0$ in the (Cost) experiments) of the
empty-set marginal $\log(1+\|a_i\|^2/(\varepsilon\sigma_i^2))$, multiplied by an independent
random factor drawn uniformly from $[0.8,1.2]$, so that cost and information
are commensurate. We generate features based on five families of covariance structures: Gaussian
(\textsc{iid}, \textsc{lowrank}, \textsc{clustered}), kernel-based (\textsc{spatial}), and
polynomial (\textsc{poly}). Details are provided in the appendix. For the maximin and matroid problem variants, we partition the ground set into $G{=}2$--$4$ objective groups and $C{=}2$--$4$ matroid strata, respectively, using $k$-means clustering. In the (Cost) experiments, we additionally cap the design size at $|S|\le k$, with the same values of $k$ as for (Card), and greedy stops once $k$ candidates are selected.

\textbf{Solvers and validation.} We implement our B\&B in C++17 (MSVC/g++\,13+) with a
single core, on a Microsoft Azure virtual machine (Windows Server) with an Intel Xeon
E5-2673 v4 CPU (2.3 GHz) and 112GB of RAM, and compare it to SCIP-SDP (built on SCIP~10.0.2) with MOSEK~11.2 as
the SDP backend on the same machine.
We cap each instance's solution time at $500$\,s, except for the
(Mat+Maximin) probe in Table~\ref{tab:regimes}, which is capped at $120$\,s. For timeout instances, the best incumbent is reported.

We report our findings in this section around three claims (\textbf{C1--C3}).

\subsection{(C1) Greedy is reliable for (Card), but less so for other variants}
\begin{figure}[t]
\centering
\begin{tikzpicture}
\begin{groupplot}[
  group style={group size=1 by 2, vertical sep=0.5cm, x descriptions at=edge bottom},
  width=\columnwidth, height=2.85cm,
  ymin=-10, ymax=43, ytick={0,10,20,30,40}, ylabel={gap (\%)}, ylabel style={font=\footnotesize},
  boxplot/draw direction=y, boxplot/box extend=0.5, boxplot/every median/.style={thick},
  xtick={1,2,3,4}, xticklabels={Card,Knap,Cost,Maximin}, xmin=0.4, xmax=4.7,
  x tick label style={font=\footnotesize}, y tick label style={font=\scriptsize},
]
% ===== panel 1: small synthetic =====
\nextgroupplot
\addplot+[boxplot={draw position=1}, bxfill] table[row sep=\\,y index=0]{0\\0\\0.192\\0\\0\\0.375\\0\\0\\0\\0\\0\\0.049\\};
\addplot+[boxplot={draw position=2}, bxfill] table[row sep=\\,y index=0]{0\\0\\10.4931\\3.63588\\14.9391\\15.3056\\12.5083\\9.14039\\};
\addplot+[boxplot={draw position=3}, bxfill] table[row sep=\\,y index=0]{5.595\\5.595\\5.595\\13.598\\13.598\\13.598\\0\\0\\0\\0\\0\\0\\3.895\\4.824\\4.824\\0\\0\\0\\0\\6.229\\6.229\\};
\addplot+[boxplot={draw position=4}, bxfill] table[row sep=\\,y index=0]{15.6533\\10.8465\\12.5525\\1.97624\\0\\2.02964\\9.31645\\4.53782\\};
\node[ttl] at (rel axis cs:0.01,0.97) {small synthetic};
\node[nlab] at (axis cs:1,-5.3){$n{=}12$}; \node[nlab] at (axis cs:2,-5.3){$n{=}8$};
\node[nlab] at (axis cs:3,-5.3){$n{=}21$}; \node[nlab] at (axis cs:4,-5.3){$n{=}8$};
\node[mlab] at (axis cs:1.3,0.0){0.0}; \node[mlab] at (axis cs:2.3,9.8){9.8};
\node[mlab] at (axis cs:3.3,3.9){3.9}; \node[mlab] at (axis cs:4.3,6.9){6.9};
% ===== panel 2: large synthetic =====
\nextgroupplot
\addplot+[boxplot={draw position=1}, bxfill] table[row sep=\\,y index=0]{0\\0\\0\\0\\0\\0\\0.213\\0.009\\0.082\\0\\1.262\\2.913\\1.642\\1.147\\0.303\\1.173\\1.54\\0.522\\};
\addplot+[boxplot={draw position=2}, bxfill] table[row sep=\\,y index=0]{10.5726\\17.3633\\24.466\\16.0403\\25.1948\\17.8157\\20.371\\14.0315\\18.8353\\14.1272\\18.8477\\15.0876\\20.6743\\16.9523\\20.2562\\21.9013\\23.9703\\16.6722\\14.4756\\2.43121\\8.15485\\5.22779\\13.2636\\7.90352\\13.6892\\5.78198\\7.31857\\4.33157\\7.71806\\3.2453\\15.8674\\6.77765\\5.49559\\6.96854\\7.09951\\4.35075\\};
\addplot+[boxplot={draw position=3}, bxfill] table[row sep=\\,y index=0]{0.217\\0\\0\\0\\1.2\\0\\0\\0\\0\\0\\8.463\\23.211\\1.154\\7.125\\4.889\\4.901\\6.706\\0\\};
\addplot+[boxplot={draw position=4}, bxfill] table[row sep=\\,y index=0]{3.74286\\3.9522\\4.1198\\5.89836\\6.48999\\2.01384\\3.38176\\3.3817\\5.19833\\2.46504\\3.24022\\3.46074\\3.62788\\4.09925\\4.41493\\3.76222\\2.15296\\3.57738\\};
\node[ttl] at (rel axis cs:0.01,0.97) {large synthetic};
\node[nlab] at (axis cs:1,-5.3){$n{=}18$}; \node[nlab] at (axis cs:2,-5.3){$n{=}36$};
\node[nlab] at (axis cs:3,-5.3){$n{=}18$}; \node[nlab] at (axis cs:4,-5.3){$n{=}18$};
\node[mlab] at (axis cs:1.3,0.1){0.1}; \node[mlab] at (axis cs:2.3,14.1){14.1};
\node[mlab] at (axis cs:3.3,0.1){0.1}; \node[mlab] at (axis cs:4.3,3.7){3.7};
\end{groupplot}
\end{tikzpicture}
\caption{Greedy's optimality gap (\%) per regime (basic greedy for Knap), for small synthetic and large synthetic
instances (box ${=}$ interquartile range, whiskers to
$1.5{\times}$IQR, dots are outliers). Labels beside each box give the median gap.}
\label{fig:gap}
\end{figure}
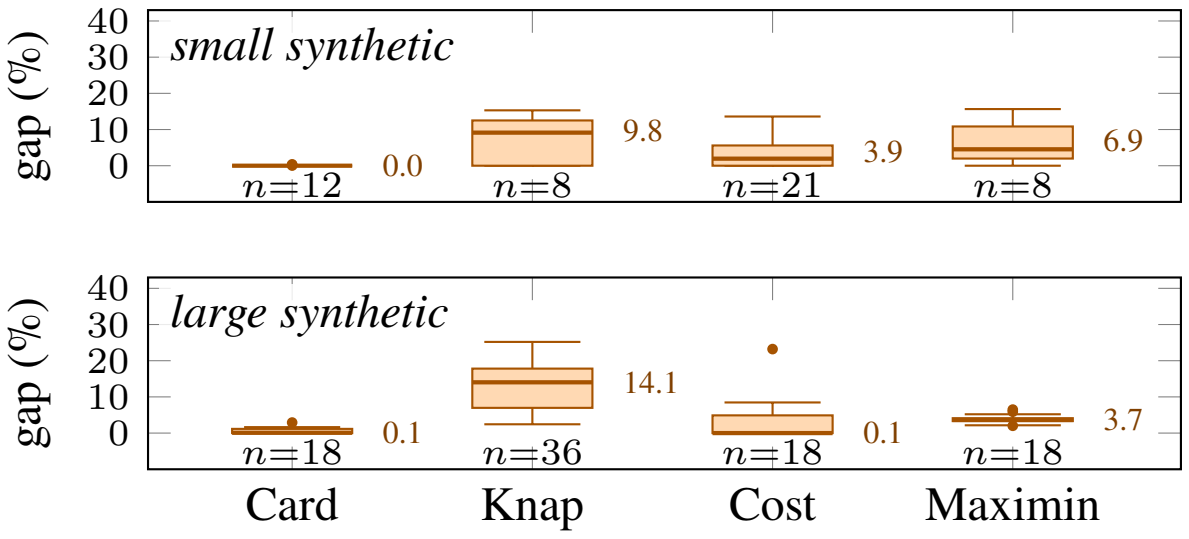

Under (Card), the greedy heuristic performs very well (worst observed optimality gap is $0.4\%$ on small and $2.9\%$ on large instances). In this case, our method contributes via certification of optimality in 
milliseconds (Table~\ref{tab:regimes}). The performance of the greedy algorithm deteriorates
markedly under other variants. Its average optimality gaps are $8.3\%$ under
(Knap) and $7.1\%$ under (Maximin) on the small synthetic instances.
Under (Mat) constraints,
optimality gaps are small ($2.3\%$ in the worst case) on small plain-objective instances but
grow to $51.3\%$ under the maximin--matroid combination
(Table~\ref{tab:regimes}). Figure~\ref{fig:gap} shows the spread of optimality gaps of the greedy heuristic for the non-matroid variants. They
concentrate near zero for (Card). For (Knap) and (Maximin) they exhibit large spreads and long upper tails, with intermittent large gaps under (Cost).

\begin{table}[t]
\centering\small
\resizebox{\columnwidth}{!}{%
\begin{tabular}{lccccc}
\toprule
 & & \multicolumn{2}{c}{greedy gap} & \multicolumn{2}{c}{our B\&B} \\
\cmidrule(lr){3-4}\cmidrule(lr){5-6}
regime & $n$ & worst & average & gap & avg time \\
\midrule
\multicolumn{6}{l}{\emph{Synthetic, small ($p\,{=}\,18$--$30$, $d\,{=}\,8$--$12$)}}\\
(Card)    & $12$ & $0.4\%$  & $0.05\%$ & $\mathbf{0\%}$ & $0.5$\,ms \\
(Knap)    & $8$  & $15.3\%$ & $8.3\%$  & $\mathbf{0\%}$ & $2.8$\,ms \\
(Cost)    & $21$ & $13.6\%$ & $4.0\%$  & $\mathbf{0\%}$ & $0.1$\,ms \\
(Maximin) & $8$  & $15.7\%$ & $7.1\%$  & $\mathbf{0\%}$ & $20$\,ms \\
\midrule
\multicolumn{6}{l}{\emph{Synthetic, matroid-constrained}}\\
(Mat), $p{=}18$--$30$ & $40$ & $2.3\%$ & $0.24\%$ & $\mathbf{0\%}$ & $3.3$\,ms \\
(Mat+Maximin), $p{=}60$ & $40$ & $51.3\%$ & $5.8\%$ & $\mathbf{0\%}^{\dagger}$ & $22$\,s \\
\bottomrule
\end{tabular}
}
\caption{Greedy gaps and B\&B performance. (Knap) uses basic greedy. (Mat) aggregates 40 balanced/skewed runs.
$^{\dagger}$For (Mat+Maximin), $38/40$ instances certify within $120$\,s. Its gap and
time summaries use certified instances. All other rows are fully certified. Greedy's
D-efficiencies and node counts: Appendix~\ref{app:extra}.}
\label{tab:regimes}
\end{table}

\subsection{(C2) Our B\&B certifies more instances than the MISDP solver, and orders of magnitude faster under (Card) and (Knap)}
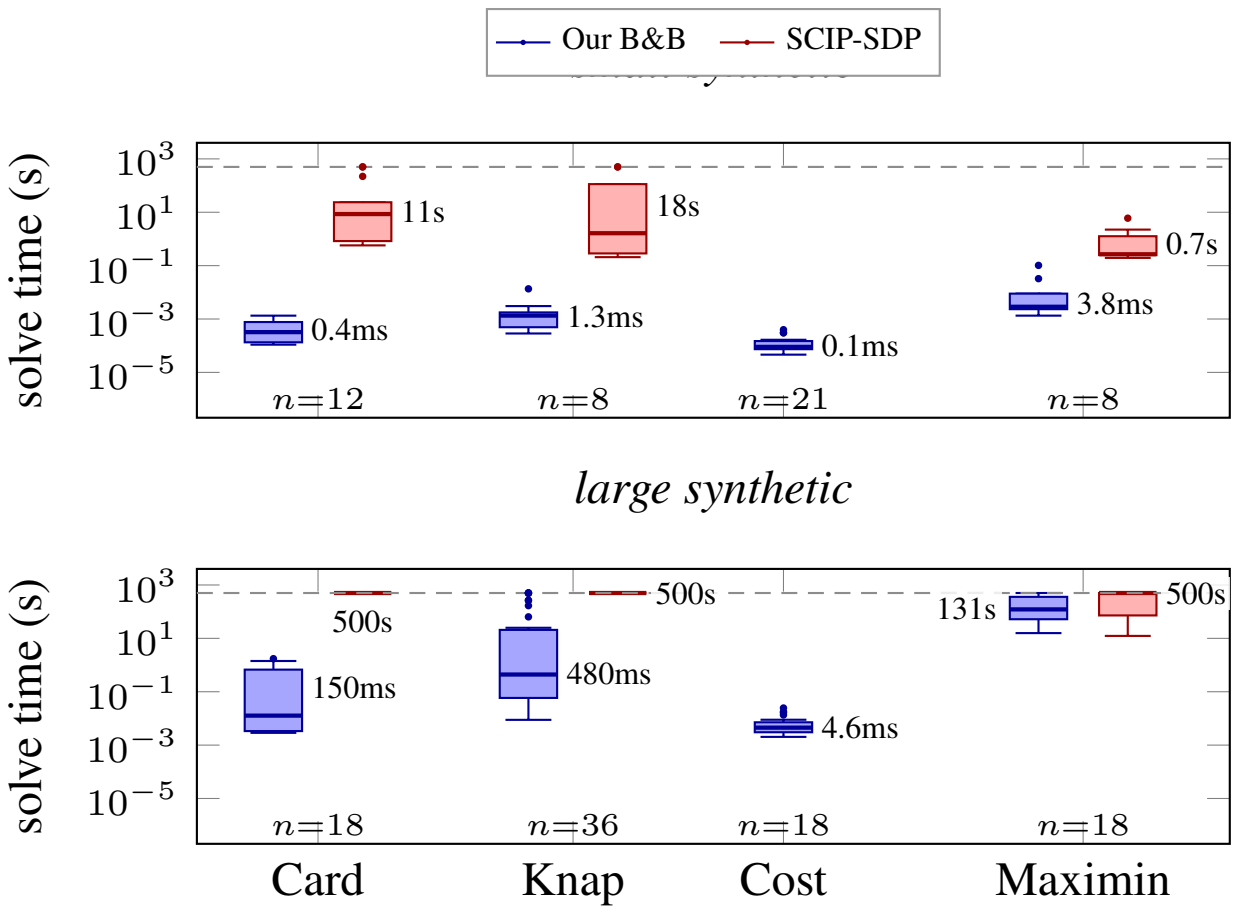
\begin{figure}[t]
\centering
\begin{tikzpicture}
\begin{groupplot}[
  group style={group size=1 by 2, vertical sep=1.0cm, x descriptions at=edge bottom},
  width=\columnwidth, height=3.4cm,
  ymode=log, ymin=2e-7, ymax=4e3, ytick={1e-5,1e-3,1e-1,1e1,1e3},
  ylabel={solve time (s)}, ylabel style={font=\footnotesize},
  boxplot/draw direction=y, boxplot/box extend=0.45, boxplot/every median/.style={thick},
  xtick={1.35,3.35,5,7.35}, xticklabels={Card,Knap,Cost,Maximin}, xmin=0.4, xmax=8.5,
  x tick label style={font=\footnotesize}, y tick label style={font=\scriptsize},
  title style={font=\small\itshape, yshift=1pt},
]
% ===== panel 1: small synthetic =====
\nextgroupplot[title={small synthetic}, legend style={at={(0.5,1.24)},anchor=south,legend columns=2,font=\tiny,draw=black!40,fill=white,inner sep=1.5pt,/tikz/every even column/.append style={column sep=4pt}},legend image post style={scale=0.6}]
\addplot+[boxplot={draw position=1},ob,forget plot] table[row sep=\\,y index=0]{0.0001211\\0.0004115\\0.0012191\\0.000134\\0.0001461\\0.0007705\\0.0001445\\0.0006317\\0.0013363\\0.0001093\\0.0003223\\0.000975\\};
\addplot+[boxplot={draw position=3},ob,forget plot] table[row sep=\\,y index=0]{0.0004922\\0.0017667\\0.0006413\\0.0030502\\0.0002871\\0.0013417\\0.001354\\0.0135142\\};
\addplot+[boxplot={draw position=5},ob,forget plot] table[row sep=\\,y index=0]{0.0001667\\0.0001271\\0.0000905\\0.0000853\\0.0000637\\0.0000912\\0.0000881\\0.0000902\\0.0000613\\0.0000538\\0.0000976\\0.0000462\\0.0001415\\0.0003007\\0.0003976\\0.0000698\\0.0000845\\0.0000783\\0.0001619\\0.0003087\\0.0001568\\};
\addplot+[boxplot={draw position=7},ob,forget plot] table[row sep=\\,y index=0]{0.0013374\\0.0028797\\0.0023355\\0.0046732\\0.0024398\\0.0089355\\0.0325045\\0.102176\\};
\addplot+[boxplot={draw position=1.7},sc,forget plot] table[row sep=\\,y index=0]{4.337\\8.551\\2.776\\13.042\\18.255\\23.706\\0.655\\0.574\\0.832\\220.878\\500\\500\\};
\addplot+[boxplot={draw position=3.7},sc,forget plot] table[row sep=\\,y index=0]{0.208\\0.287\\0.65\\1.64\\33.723\\113.226\\500\\500\\};
\addplot+[boxplot={draw position=7.7},sc,forget plot] table[row sep=\\,y index=0]{0.195\\0.264\\0.267\\0.249\\1.265\\1.116\\5.992\\2.239\\};
\draw[densely dashed,black!45] (axis cs:0.4,500)--(axis cs:8.5,500);
\node[ml] at (axis cs:1.25,0.0004){0.4ms}; \node[ml] at (axis cs:3.25,0.0013){1.3ms}; \node[ml] at (axis cs:5.25,0.0001){0.1ms}; \node[ml] at (axis cs:7.25,0.0038){3.8ms};
\node[ml] at (axis cs:1.95,11){11s}; \node[ml] at (axis cs:3.95,18){18s}; \node[ml] at (axis cs:7.95,0.69){0.7s};
\node[nl] at (axis cs:1.35,1e-6){$n{=}12$}; \node[nl] at (axis cs:3.35,1e-6){$n{=}8$}; \node[nl] at (axis cs:5,1e-6){$n{=}21$}; \node[nl] at (axis cs:7.35,1e-6){$n{=}8$};
\addlegendimage{ob}\addlegendentry{Our B\&B}\addlegendimage{sc}\addlegendentry{SCIP-SDP}
% ===== panel 2: large synthetic =====
\nextgroupplot[title={large synthetic}]
\addplot+[boxplot={draw position=1},ob] table[row sep=\\,y index=0]{0.0033105\\0.0030265\\0.0028801\\0.0048656\\0.0033449\\0.0033601\\0.0127202\\0.0079175\\0.0064804\\0.286249\\0.707839\\1.23931\\0.484409\\0.719185\\1.41739\\0.639048\\0.570972\\1.73154\\};
\addplot+[boxplot={draw position=3},ob] table[row sep=\\,y index=0]{0.244988\\0.228767\\0.0140895\\0.0088387\\0.058551\\0.0311486\\1.3279\\6.39095\\24.8987\\1.90957\\20.7542\\0.0233904\\168.195\\0.169749\\63.9252\\0.0637429\\0.0144346\\0.441315\\0.0474125\\4.50453\\0.0348405\\5.93536\\0.0390668\\3.29134\\0.269632\\500\\0.301601\\265.151\\0.648281\\263.847\\0.391886\\500\\0.33457\\492.004\\0.519533\\500\\};
\addplot+[boxplot={draw position=5},ob] table[row sep=\\,y index=0]{0.0026189\\0.0024697\\0.0020327\\0.0027983\\0.0041549\\0.0033402\\0.0046636\\0.0036787\\0.0050893\\0.0032634\\0.0045108\\0.0051156\\0.0054049\\0.0134518\\0.0163736\\0.0178645\\0.0245338\\0.0089241\\};
\addplot+[boxplot={draw position=7},ob] table[row sep=\\,y index=0]{64.1908\\39.8975\\73.6375\\467.588\\303.641\\414.423\\500\\500\\500\\28.0822\\24.6405\\15.7294\\118.409\\80.6728\\139.831\\121.721\\186.147\\222.115\\};
\addplot+[boxplot={draw position=1.7},sc] table[row sep=\\,y index=0]{500\\500\\500\\500\\500\\500\\500\\500\\500\\500\\500\\500\\500\\500\\500\\500\\500\\500\\};
\addplot+[boxplot={draw position=3.7},sc] table[row sep=\\,y index=0]{500\\500\\500\\500\\500\\500\\500\\500\\500\\500\\500\\500\\500\\500\\500\\500\\500\\500\\500\\500\\500\\500\\500\\500\\500\\500\\500\\500\\500\\500\\500\\500\\500\\500\\500\\500\\};
\addplot+[boxplot={draw position=7.7},sc] table[row sep=\\,y index=0]{500\\500\\500\\500\\500\\500\\500\\500\\500\\17.282\\274.727\\12.346\\64.582\\500\\79.966\\105.337\\500\\63.696\\};
\draw[densely dashed,black!45] (axis cs:0.4,500)--(axis cs:8.5,500);
\node[ml] at (axis cs:1.25,0.15){150ms}; \node[ml] at (axis cs:3.25,0.48){480ms}; \node[ml] at (axis cs:5.25,0.0046){4.6ms}; \node[mlL] at (axis cs:6.72,131){131s};
\node[anchor=north,font=\tiny,inner sep=1pt,fill=white,fill opacity=0.85,text opacity=1] at (axis cs:1.7,200){500s}; \node[ml] at (axis cs:3.95,500){500s}; \node[ml] at (axis cs:7.95,500){500s};
\node[nl] at (axis cs:1.35,1e-6){$n{=}18$}; \node[nl] at (axis cs:3.35,1e-6){$n{=}36$}; \node[nl] at (axis cs:5,1e-6){$n{=}18$}; \node[nl] at (axis cs:7.35,1e-6){$n{=}18$};
\end{groupplot}
\end{tikzpicture}
\caption{Solve times per regime in log scale, our B\&B (blue) vs.\ SCIP-SDP (red) solver, for
small and large synthetic instances. Labels beside each box give its median.
Time limit set at $500$\,s cap (dashed line); (Cost) has no MISDP formulation.}
\label{fig:scaling}
\end{figure}

Table~\ref{tab:solver} and Figure~\ref{fig:scaling} compare against the MISDP
formulation~\eqref{eq:misdp} solved by SCIP-SDP, which returns the same optimal values
wherever it finishes. On the small instances, SCIP-SDP is orders of magnitude slower than our method, and times out for small synthetic instances ($p{=}30$, $d{=}12$) under (Card) with $k\ge6$ and under (Knap) at both budget levels. Our B\&B algorithm is able to solve all small instances to certified optimality. For small instances that both
solvers finish, our method generates the optimal solution $10^2$--$10^6\times$ faster for (Card) and (Knap), and $10^1$--$10^2\times$ for (Maximin). Our threading operation provides substantial acceleration: per-node refactorization in place of threaded updates reduces (Knap) throughput from
${\approx}10^{5}$ to ${\approx}8{\times}10^{3}$ nodes per second at $d{=}40$,
consistent with Proposition~\ref{prop:thread-complexity}. On the large synthetic
instances, the SCIP-SDP solver solves \emph{none} of (Card) and (Knap) instances within the time limit and 7/18 of (Maximin) instances, while our method solves $18/18$ (Card),  $33/36$ (Knap), and $15/18$ (Maximin) instances to certified optimality. On the seven large (Maximin) instances that both solvers certify, average solve times are similar ($96$\,s for our B\&B vs.\ $88$\,s for SCIP-SDP), and SCIP-SDP is faster on six, by a factor of $1.2$--$3.5$. These are the easier \textsc{spatial} instances, which both solvers certify within $300$\,s. On the harder \textsc{iid} instances, SCIP-SDP certifies none, whereas our B\&B certifies $6/9$.

\begin{table}[t]
\centering\small
\resizebox{\columnwidth}{!}{%
\begin{tabular}{lcccccc}
\toprule
 & & \multicolumn{2}{c}{our B\&B} & \multicolumn{2}{c}{SCIP-SDP} & \\
\cmidrule(lr){3-4}\cmidrule(lr){5-6}
regime & $n$ & solves & avg/worst & solves & avg/worst & speedup \\
\midrule
\multicolumn{7}{l}{\emph{Small synthetic ($p\,{=}\,18$--$30$, $d\,{=}\,8$--$12$)}}\\
(Card)    & $12$ & $12/12$ & $0.5$/$1.3$\,ms & $10/12$ & $29$/$221$\,s   & $10^2$--$10^6\times$ \\
(Knap)    & $8$  & $8/8$   & $2.8$/$14$\,ms  & $6/8$   & $25$/$113$\,s   & $10^2$--$10^5\times$ \\
(Cost)    & $21$ & $21/21$ & $0.1$/$0.4$\,ms & ---     & ---             & --- \\
(Maximin) & $8$  & $8/8$   & $20$/$102$\,ms  & $8/8$   & $1.4$/$6.0$\,s  & $10^1$--$10^2\times$ \\
\midrule
\multicolumn{7}{l}{\emph{Large synthetic ($p\,{=}\,60$--$80$, $d\,{=}\,60$--$80$)}}\\
(Card)            & $18$ & $18/18$ & $0.4$/$1.7$\,s & $0/18$  & \emph{timeout} & --- \\
(Knap)            & $36$ & $33/36$ & $40$/$492$\,s  & $0/36$  & \emph{timeout} & --- \\
(Cost)            & $18$ & $18/18$ & $7$/$25$\,ms   & ---     & ---            & --- \\
(Maximin) & $18$ & $15/18$ & $153$/$468$\,s & $7/18$ & $88$/$275$\,s & $0.3$--$11\times$ \\
\bottomrule
\end{tabular}
}
\caption{Solver comparison aggregated over all instances per group. ``solves'': instances
certified within the $500$\,s limit. ``Avg/worst'': wall-clock time over certified runs.
``Speedup'': per-instance range where both solvers finish. (Cost) has no MISDP comparator.}
\label{tab:solver}
\end{table}

\subsection{(C3) Single B\&B framework handles all variants}
As described in Section~\ref{sec:branch}, our B\&B solver maximizes the additive surrogate \eqref{eq:additive} at each node, which can be done in closed form for all problem variants considered. 

\textbf{(Cost).} The (Cost) setting cannot be handled by generic MISDP solvers, 
because the determinant-root reformulation does not accommodate an additive cost term. Thus our
solver is the only exact method evaluated for this case. Despite the loss of monotonicity, all
$39$ small and large instances certify in under $0.03$\,s each, whereas the
performance of the greedy algorithm is inconsistent, up to $13.6\%$ (small) and $23.2\%$
(large) suboptimal.

\textbf{(Knap).} We find that the inexpensive greedy variants do not perform well reliably. The basic and ratio (and modified) variants are $18.5\%$ and $2.5\%$ suboptimal, respectively, on average on large \textsc{iid}, but the latter is $9.4\%$ suboptimal on
average on \textsc{lowrank} instances (while the basic variant identifies the optimal solution).  Convex relaxation with rounding is
similarly structure-dependent: its average (worst) gap is $9.1\%$ ($12.6\%$) on small
\textsc{iid} instances, and $2.8\%$ ($7.7\%$) and $1.3\%$ ($7.3\%$) on large \textsc{iid} and
\textsc{spatial} instances. The only heuristic that performs near optimal reliably, \emph{enum3}, enumerates $\binom{p}{3}$ seed sets and is far slower than our
exact solver on comparable instances. In this regime, exact optimization is therefore no
more expensive than the strongest available heuristic and additionally provides an optimality
certificate.

\textbf{(Mat).} Table~\ref{tab:regimes} (matroid-constrained rows) summarizes the
partition-matroid variants: plain D-optimality under quotas and the (Mat+Maximin)
combination in which the same partition serves as objective groups and strata. We make two observations: First, the
degradation of the greedy algorithm under (Mat) is substantial:
its optimality gap reaches $2.3\%$ on small plain-objective instances and $51.3\%$ on larger
instances under (Mat+Maximin). Second, the feasibility-aware
additive bound \eqref{eq:matbound} is tighter under (Mat) than under (Card), leading to improved solution times: at $p = 60$, (Mat+Maximin) certifies $95\%$ of instances
versus $57\%$ for (Maximin) under (Card) at the same budget.

\section{Real Datasets \& Downstream Benefits}\label{sec:real}
\textbf{Intel Berkeley.} We use the Intel Berkeley dataset \cite{krause2008}, which contains
temperature and humidity readings from $p{=}58$ sensor IDs ($55$ of which report data). We consider 
the top-$d$
principal-component loadings of the sensor covariance matrix ($d{=}12$) as features. The maximin groups and matroid strata are defined by six
$k$-means spatial regions. We consider a range of budget levels 
($k\in\{12,18,24,30,36\}$ for (Mat), $\beta\in\{0.15,0.25,0.35\}$ for (Knap)). We also set acquisition costs consistently as in the synthetic
instances. The solution time limit is set to $600$\,s.

The downstream task is field reconstruction: from the readings of the selected subset of $S$ sensors
alone, predict the readings at all $p$ sensors (including the ones not selected). For each sensor, we fit a ridge regression of
its temperature (or humidity) on the readings of the sensors in $S$, and a logistic regression
of whether its reading exceeds the network mean ($22^\circ$C or 40\%, to the nearest integer),
using the training epochs as samples.

\textbf{California Housing.} From the $20{,}640$ block groups
\cite{pace1997}, each split assigns $70\%$ to training, holds out $2{,}000$ for testing,
and samples $p{=}40$ training rows as candidates. Each row contains six standardized
housing covariates (listed in Appendix~\ref{app:california}). We consider
$k\in\{16,20,24,28,32\}$ (Mat) and $\beta\in\{0.15,0.25,0.35\}$ (Knap).
Acquisition cost is set to the (normalized) inverse of a fixed-radius neighborhood-population proxy. Maximin groups and matroid clusters are set via $k$-means clusters similarly to the Intel Berkeley dataset. Solution times are limited to $300$\,s.

The downstream learning task is to predict median house value (in units of \$100{,}000) using ridge regression. Full results, including a Gamma regression extension, are provided in Appendix~\ref{app:california}.

\textbf{Downstream protocol.} The downstream protocol is described in Appendix~\ref{app:splits}. We use five hold-out splits; the random baseline averages five random feasible designs per configuration. We use the training data to obtain principal component bases, cluster centers, and GLM
pilot weights, before applying them to test data. After optimizing the design, we also fit ridge and logistic regression models using the training data, before evaluating the fitted models on test data. Each row reports the mean $\pm$ sd of the gain in downstream RMSE or classification error $L$ (defined below) over all combinations of split and
design setting (budget $k$ or $\beta$, and quota regime): $15$ runs per knapsack row and $50$ per
quota row. We caution that the mean $\pm$ sd values should be interpreted as descriptive summaries rather than independent
replicates, because the instances within a split are dependent. For maximin variants, we compute the error separately for each group and report the
worst-performing group: for California Housing, a separate model is fitted on the selected rows
of each group, while for Intel Berkeley the per-sensor models are unchanged and errors are
pooled over the sensors in each region. Gains are $100(L_b-L_{\rm B\&B})/L_b$ for baseline $b$ and
RMSE or classification error $L$, with positive values favoring our B\&B solution. Per-split absolute metrics and greedy's D-efficiencies are reported in Appendix~\ref{app:extra}.

\textbf{Findings: Certificates and downstream behavior.}
We test how closing the upstream optimality gap changes downstream predictive accuracy on test data from the Intel Berkeley and California Housing datasets.
The ridge
regression and logistic regression results are shown in Table~\ref{tab:table4a} and Table~\ref{tab:table5a}, respectively. 

\begin{table}[t]
\centering\small
\resizebox{\columnwidth}{!}{%
\begin{tabular}{llccc}
\toprule
dataset/target & constraint & gap (\%) & greedy gain (\%) & random gain (\%) \\
\midrule
\multicolumn{5}{l}{\emph{Plain D-opt objective}}\\
temperature & knapsack          & $6.4$ & $+6.2\pm13.1$ & $+6.7\pm11.2$ \\
temperature & matroid ($G{=}6$) & ${\approx}0.0$ & $+3.1\pm7.2$ & $+27.3\pm15.7$ \\
humidity    & knapsack          & $9.5$ & $+7.5\pm7.0$ & $-0.6\pm4.7$ \\
humidity    & matroid ($G{=}6$) & ${\approx}0.0$ & $+0.9\pm3.1$ & $+18.9\pm13.6$ \\
CA house value & knapsack & $8.8$ & $+3.2\pm15.1$ & $+12.2\pm13.0$ \\
CA house value & matroid ($G{=}2$) & ${\approx}0.0$ & $-0.9\pm3.6$ & $0.0\pm7.6$ \\
\midrule
\multicolumn{5}{l}{\emph{Maximin objective}}\\
temperature & knapsack          & $27.8^{\dagger}$ & $+14.7\pm14.1$ & $+12.3\pm16.6$ \\
temperature & matroid ($G{=}6$) & $3.1$  & $+5.6\pm13.2$ & $+11.1\pm23.8$ \\
humidity    & knapsack          & $13.4$ & $-5.8\pm14.0$ & $+7.3\pm11.9$ \\
humidity    & matroid ($G{=}6$) & $1.5$  & $+7.5\pm20.9$ & $+23.8\pm22.5$ \\
CA house value & knapsack & $6.3$ & $+15.5\pm13.5$ & $+22.5\pm9.6$ \\
CA house value & matroid ($G{=}2$) & $0.4$ & $-4.4\pm13.1$ & $+0.8\pm13.6$ \\
\bottomrule
\end{tabular}
}
\caption{Mean upstream optimality gap of greedy design and downstream ridge-RMSE reduction of the B\&B design (mean $\pm$ sd) relative to greedy and random designs on Intel Berkeley and California
Housing. $n$ per target is $(15,50,15,50)$ in row order.
All rows are fully certified except the row marked $^\dagger$: Intel
temperature--maximin--knapsack ($6/15$ certified). Its gap uses the best incumbent on
time-limited runs, a lower bound.}
\label{tab:table4a}
\end{table}

\begin{table}[t]
\centering\small
\resizebox{\columnwidth}{!}{%
\begin{tabular}{llccc}
\toprule
dataset/target & constraint & gap (\%) & greedy gain (\%) & random gain (\%) \\
\midrule
\multicolumn{5}{l}{\emph{Plain D-opt objective}}\\
temperature & knapsack          & $20.8$ & $+20.2\pm14.7$ & $+14.5\pm10.1$ \\
temperature & matroid ($G{=}6$) & ${\approx}0.0$ & $+0.07\pm0.23$ & $+4.0\pm7.6$ \\
humidity    & knapsack          & $31.2$ & $+37.5\pm8.2$ & $+27.8\pm7.3$ \\
humidity    & matroid ($G{=}6$) & ${\approx}0.0$ & $+4.9\pm4.6$ & $+11.1\pm6.7$ \\
\midrule
\multicolumn{5}{l}{\emph{Maximin objective}}\\
temperature & knapsack          & $44.2^{\dagger}$ & $+1.7\pm16.6$ & $-5.4\pm10.3$ \\
temperature & matroid ($G{=}6$) & $3.3$  & $+2.7\pm6.8$ & $-3.9\pm8.7$ \\
humidity    & knapsack          & $21.7$ & $+11.0\pm9.1$ & $-2.1\pm16.3$ \\
humidity    & matroid ($G{=}6$) & $2.2$  & $+5.8\pm6.8$ & $+5.5\pm8.4$ \\
\bottomrule
\end{tabular}
}
\caption{Mean upstream optimality gap of greedy design and downstream accuracy gain (mean $\pm$ sd) of the
B\&B design relative to greedy and random designs on Intel Berkeley. Accuracy gain is
the reduction in error rate ($1{-}$accuracy), so positive values favor the
B\&B design. $n$ per target is $(15,50,15,50)$ in row order. $^\dagger$Not fully certified ($10/15$). As in Table~\ref{tab:table4a}, the gap uses the
best incumbent on time-limited runs and is a lower bound.}
\label{tab:table5a}
\end{table}

Under plain D-optimality with (Knap), closing upstream gaps of $6.4\%$ and $9.5\%$
translates into downstream RMSE reductions of $6.2\%$ for temperature and
$7.5\%$ for humidity under ridge regression. The downstream logistic regression results show the same favorable direction for
the plain-objective rows except temperature under (Mat), where the upstream optimality gap of the greedy baseline is already
near zero.

Under the maximin objective, the B\&B design usually outperforms the greedy design in downstream predictive performance. The two exception cases under ridge regression are house value under (Mat) (a $0.4\%$ upstream gap
and $4.4\%$ downstream loss) and humidity under (Knap) (a $13.4\%$ gap and $5.8\%$ loss).
The latter suggests that the maximin objective does not always align with downstream ridge regression performance, and the effect may be amplified by the focused
selection of (Knap) and worst-group criterion of (Maximin).

Overall, upstream optimality certificates usually translate into downstream predictive
performance improvements. In cases that they do not, the certificate helps identify the cause as objective--metric
mismatch rather than optimization (heuristic) quality.

\textbf{Scope and limitations.} While the two real datasets provide an illustration of the potential for our approach,  they do not provide conclusive evidence of downstream gains under all problem settings. The alignment between the D-optimality objective and downstream predictive performance is context-dependent, and remains an important direction for future research.

\section{Conclusion}
We propose a unified B\&B framework for constrained D-optimal experiment design that utilizes submodularity-inspired additive bounds and threaded $\logdet$ updates. Our results show its effectiveness in both computing and certifying the optimal solution, while the canonical greedy heuristic can sometimes suffer from optimality gaps as large as 51\%, and does not provide optimality certificates even in instances it does perform well. Furthermore, in cases where the D-optimality criterion misaligns with downstream predictive performance, our optimality certificate helps diagnose the true reason by distinguishing between heuristic suboptimality and objective mismatch. 

\newpage

\begingroup
\sloppy
\bibliography{refs}
\endgroup

\appendix
\twocolumn[
\begin{center}
{\LARGE\bfseries Technical Supplement for:\\[2pt] Certifiably Optimal D-Optimal Design via Submodular Branch-and-Bound}
\end{center}
\vspace{1em}
]

\section{Extension to Generalized Linear Models}\label{app:glm}
This appendix gives the details of the GLM extension outlined in Remark~\ref{rem:glm}, which
underlies two downstream studies: logistic regression on Intel Berkeley (Table~\ref{tab:table5a})
and Gamma regression on California Housing (Appendix~\ref{app:california}).

\textbf{Local linearization.} Consider a GLM of the form $y_i\mid a_i\sim
\text{ExpFamily}(a_i^\top\theta)$, and a fixed pilot parameter estimate $\theta_0$
(e.g.\ fitted on a small labeled pilot). Following the locally optimal design approach \cite{ford1992,atkinsonwoods2015}, we linearize the GLM's Fisher information at $\theta_0$ to obtain a fixed-weight linear design problem. 

The Fisher information contributed by acquiring candidate $i$, evaluated at $\theta_0$,
is $w_i(\theta_0)\,a_ia_i^\top$, where $w_i(\theta_0)=\operatorname{Var}(y_i\mid
a_i;\theta_0)$ is the GLM's variance function at $\theta_0$. For logistic regression, we have
$w_i(\theta_0)=\mu_i(1-\mu_i)$ with $\mu_i=\operatorname{sigmoid}(a_i^\top\theta_0)$. The
locally-linearized experimental design problem replaces \eqref{eq:info} with
\begin{equation}
M(S;\theta_0) = \varepsilon I + \sum_{i\in S} w_i(\theta_0)\,a_ia_i^\top,
\label{eq:glminfo}
\end{equation}
and the D-optimal objective becomes $f(S;\theta_0)=\logdet M(S;\theta_0)$.

\begin{proposition}[Local D-optimality criterion for GLMs is submodular]\label{prop:glm}
For any fixed $\theta_0$ and fixed nonnegative weights $\{w_i(\theta_0)\}_{i\in N}$,
$f(\cdot\,;\theta_0)$ is monotone submodular in $S$.
\end{proposition}
\begin{proof}
Identical to the proof of Proposition~\ref{prop:logdet}, with $1/\sigma_i^2$ replaced by
$w_i(\theta_0)$ throughout: the matrix determinant lemma gives
$\Delta_j(S;\theta_0)=\log(1+w_j(\theta_0)\,a_j^\top M(S;\theta_0)^{-1}a_j)$, which is
nonincreasing in $S$ (since $M(S;\theta_0)^{-1}$ is nonincreasing in the Loewner order) and
nonnegative, since $w_j(\theta_0)\ge0$.
\end{proof}

\begin{corollary} \label{cor:glm}
Propositions~\ref{prop:additive}--\ref{prop:thread-complexity},
Algorithm~\ref{alg:thread}, and Theorem~\ref{thm:correctness} remain valid for the
locally-linearized GLM experimental design problem \eqref{eq:glminfo} under the (Card), (Knap), (Mat), (Cost), and
(Maximin) variants.
\end{corollary}

This follows because the bounds and the correctness argument
(Propositions~\ref{prop:additive}--\ref{prop:maximin-bound} and Theorem~\ref{thm:correctness})
use only the monotonicity and submodularity of $f$, which hold for $f(\cdot\,;\theta_0)$ by
Proposition~\ref{prop:glm}. The threaded updates (Algorithm~\ref{alg:thread} and
Proposition~\ref{prop:thread-complexity}) use only the fact that selecting candidate $j$ adds
the rank-one term $w_j(\theta_0)\,a_ja_j^\top$ to the information matrix, which
\eqref{eq:glminfo} preserves. Therefore, the B\&B implementation extends to GLMs with no further modifications, except for computing the weights $w_i(\theta_0)$ from the pilot $\theta_0$ as a preprocessing step.
Appendices~\ref{app:ksweep} and~\ref{app:california} describe how the weights and
downstream models are constructed for the two datasets.

\section{Synthetic Instance Generators}
In each synthetic instance, we (independently, unless otherwise specified) draw $p$ candidate feature vectors $a_i\in\R^d$, associated with each candidate $i = 1,\ldots, p$, as follows.  
\begin{itemize}
\item \textbf{iid:} $a_i\sim\mathcal{N}(0,I_d)$, i.i.d.\ across $i$ and
coordinates. This setting assumes no dependence structure and serves as a reference case.
\item \textbf{lowrank:} $a_i = Bu_i+\eta_i$, where $B\in\R^{d\times r}$ is a loading matrix
shared by all candidates, with entries drawn i.i.d.\ from $\mathcal{N}(0,1)$ and default
$r=\lfloor d/3\rfloor$. For each candidate $i$, $u_i \sim \mathcal{N}(0,I_r)$ is the vector of
latent factors and $\eta_i\sim\mathcal{N}(0,0.1^2 I_d)$ is small additive noise. In this
setting, candidates concentrate near an $r$-dimensional subspace.
\item \textbf{clustered:} $K=\max(2,\lfloor p/8\rfloor)$ clusters with centers
$c_k\sim\mathcal{N}(0,I_d)$ are drawn. Then each $a_i = c_{k(i)} + 0.15\,\xi_i$, with
$k(i)$ uniform over $\{1,\ldots,K\}$ and $\xi_i\sim\mathcal{N}(0,I_d)$. This yields many
near-duplicate candidates.
\item \textbf{spatial:} each candidate is placed at a random location
$\text{loc}_i\sim\text{Unif}([0,1]^2)$. $d$ random Fourier features are built from
frequencies $\omega_j\sim\mathcal{N}(0,\ell^{-2}I_2)$ and phases $b_j\sim\text{Unif}[0,2\pi)$
(length scale $\ell=0.3$ by default), giving
$a_{i,j}=\sqrt{2/d}\cos(\omega_j^\top\text{loc}_i+b_j)$. This is the standard random Fourier 
feature approximation to a Gaussian process with an RBF kernel of length scale $\ell$, which ensures
nearby locations have correlated features.
\item \textbf{poly:} each candidate draws a scalar covariate $x_i\sim\text{Unif}[-1,1]$
independently, and the feature vector $a_i=(T_0(x_i),\ldots,T_{d-1}(x_i))^\top$, where $T_k$ is the degree-$k$
Chebyshev polynomial, i.e., $T_0(x)=1$, $T_1(x)=x$ and $T_k(x)=2xT_{k-1}(x)-T_{k-2}(x)$.
This replicates the classical setting
for polynomial regression design.
\end{itemize}
In all families, noise variances $\sigma_i^2=1$ and costs $c_i$ are set as described in
Section~\ref{sec:synthetic}. The generator and full instance suite are released with the code.

\section{Downstream Train/Test Split Protocol}\label{app:splits}
The real datasets in Section~\ref{sec:real} each use five train/test splits, described here.

\textbf{Intel Berkeley.} This dataset is in the form of a time
series (temperature/humidity records over time). The splits are constructed to respect
temporal ordering (to prevent leakage), based on a rolling-origin scheme: for split $s\in\{0,\ldots,4\}$
out of $T$ total epochs, a contiguous window equal to 80\% of the series length is placed starting at offset $(T-0.8T)\,s/4$ (with the window length and offset rounded to the nearest integer), such that the five windows are spread evenly through the available range. Within each of the five windows, the first $60\%$ of epochs are used for training and the following $20\%$ are used for testing. Training always
precedes testing within a split, and the five windows give five distinct train/test
replicates spanning different portions of the timeline.

\textbf{California Housing.} For each of five fixed seeds,
we randomly assign $70\%$ of the observations to training and hold out $2{,}000$ other rows
as the test set. The candidate pool is drawn from the training partition
(Appendix~\ref{app:california}).

\section{Intel Berkeley: Logistic Regression Setup and Full Budget Sweeps}\label{app:ksweep}
\textbf{Field-reconstruction weights.} Corollary~\ref{cor:glm} presumes a single pilot
$\theta_0$ shared across candidates, which is natural when each candidate carries its own
feature/outcome pair (e.g.\ a tabular classification instance). Instead, the Intel dataset application seeks to reconstruct a shared latent field. For each candidate $i$, the feature $a_i$ is
a principal component loading. We project the centered training-window readings (missing readings filled with the sensor
mean) onto the principal component basis to obtain the latent state $z_t$ at each epoch $t$,
reconstruct candidate $i$'s latent value $r_i(t)=a_i^\top z_t$, and calibrate a single
\emph{global} scale $\kappa$ by pooling every observed (candidate, training epoch) pair into one
one-parameter logistic fit, $y_{t,i}\sim\operatorname{Bernoulli}(\operatorname{sigmoid}
(\kappa(r_i(t)-o_i)))$, with offset $o_i$ fixed by the classification threshold. Averaging
$\mu_i(t)(1-\mu_i(t))$ over the training epochs at which candidate $i$ is observed gives one fixed weight
$w_i=\overline{\mu_i(1-\mu_i)}$ per candidate, which replaces $w_i(\theta_0)$ in
\eqref{eq:glminfo}.

\textbf{Downstream logistic regression.} 
Given a design $S$, we fit one classifier per sensor
$j\in N$, i.e., $p$ classifiers that share the same features from $S$. Each is fitted using the logistic
regression routine in the scikit-learn library (with an intercept, an $\ell_2$ penalty, $C=1$, and the \texttt{lbfgs}
solver) to predict whether sensor $j$'s reading exceeds the threshold, using the centered
readings of sensors in $S$ as features and the training epochs as samples. We evaluate
each classifier on the test epochs and pool accuracy over all (sensor, test epoch) pairs in the
network, or in each region under the maximin objective. 

\textbf{Full budget sweeps.} Tables~\ref{tab:t4full} and~\ref{tab:t5full} give the per-budget breakdown underlying the
Intel rows of Tables~\ref{tab:table4a} and~\ref{tab:table5a}.

\begin{table}[!t]
\centering\small
\begin{tabular}{llccc}
\toprule
constr. & $k$/$\beta$ & gap & greedy & random \\
\midrule
\multicolumn{5}{l}{\emph{temperature, plain}}\\
mat & $12$ & $0.00$\% & $0.81$\% & $16.69$\% \\
mat & $18$ & $0.04$\% & $0.23$\% & $25.67$\% \\
mat & $24$ & $0.01$\% & $2.45$\% & $29.20$\% \\
mat & $30$ & $0.00$\% & $6.20$\% & $32.36$\% \\
mat & $36$ & $0.00$\% & $6.06$\% & $32.42$\% \\
knap & $0.15$ & $7.73$\% & $-0.31$\% & $0.33$\% \\
knap & $0.25$ & $6.21$\% & $3.53$\% & $5.29$\% \\
knap & $0.35$ & $5.39$\% & $15.36$\% & $14.37$\% \\
\midrule
\multicolumn{5}{l}{\emph{temperature, maximin}}\\
mat & $12$ & $9.29$\% & $10.00$\% & $13.54$\% \\
mat & $18$ & $5.31$\% & $8.88$\% & $13.16$\% \\
mat & $24$ & $0.72$\% & $2.73$\% & $14.50$\% \\
mat & $30$ & $0.06$\% & $4.15$\% & $11.47$\% \\
mat & $36$ & $0.00$\% & $2.26$\% & $3.06$\% \\
knap & $0.15$ & $24.14$\% & $14.53$\% & $13.89$\% \\
knap & $0.25$ & $33.88$\% & $12.40$\% & $12.82$\% \\
knap & $0.35$ & $25.33$\% & $17.13$\% & $10.33$\% \\
\midrule
\multicolumn{5}{l}{\emph{humidity, plain}}\\
mat & $12$ & $0.06$\% & $3.20$\% & $17.06$\% \\
mat & $18$ & $0.00$\% & $1.76$\% & $18.82$\% \\
mat & $24$ & $0.01$\% & $0.59$\% & $18.26$\% \\
mat & $30$ & $0.00$\% & $0.32$\% & $19.96$\% \\
mat & $36$ & $0.00$\% & $-1.25$\% & $20.42$\% \\
knap & $0.15$ & $14.67$\% & $1.69$\% & $-1.61$\% \\
knap & $0.25$ & $7.88$\% & $11.80$\% & $2.00$\% \\
knap & $0.35$ & $5.81$\% & $9.07$\% & $-2.27$\% \\
\midrule
\multicolumn{5}{l}{\emph{humidity, maximin}}\\
mat & $12$ & $1.28$\% & $5.64$\% & $22.00$\% \\
mat & $18$ & $1.95$\% & $3.94$\% & $23.12$\% \\
mat & $24$ & $1.98$\% & $11.99$\% & $25.32$\% \\
mat & $30$ & $1.44$\% & $10.53$\% & $25.50$\% \\
mat & $36$ & $0.97$\% & $5.51$\% & $23.17$\% \\
knap & $0.15$ & $15.65$\% & $-8.08$\% & $7.09$\% \\
knap & $0.25$ & $12.45$\% & $-1.78$\% & $8.97$\% \\
knap & $0.35$ & $12.12$\% & $-7.46$\% & $5.71$\% \\
\bottomrule
\end{tabular}
\caption{Full per-budget breakdown for Table \ref{tab:table4a} (ridge regression for Intel Berkeley): upstream optimality gap for greedy, downstream RMSE improvement of the B\&B design over greedy and random designs. $n{=}10$/matroid row (5 splits $\times$ 2 cap regimes),
$n{=}5$/knapsack row. Temperature--maximin--knapsack gaps use the best incumbent on time-limited runs.}
\label{tab:t4full}
\end{table}
\begin{table}[!t]
\centering\small
\begin{tabular}{llccc}
\toprule
constr. & $k$/$\beta$ & gap & greedy & random \\
\midrule
\multicolumn{5}{l}{\emph{temperature, plain}}\\
mat & $12$ & $0.00$\% & $-0.07$\% & $7.43$\% \\
mat & $18$ & $0.00$\% & $0.01$\% & $6.39$\% \\
mat & $24$ & $0.00$\% & $0.04$\% & $2.78$\% \\
mat & $30$ & $0.00$\% & $0.17$\% & $2.91$\% \\
mat & $36$ & $0.00$\% & $0.19$\% & $0.40$\% \\
knap & $0.15$ & $14.67$\% & $14.44$\% & $10.51$\% \\
knap & $0.25$ & $25.26$\% & $18.11$\% & $13.83$\% \\
knap & $0.35$ & $22.45$\% & $27.95$\% & $19.14$\% \\
\midrule
\multicolumn{5}{l}{\emph{temperature, maximin}}\\
mat & $12$ & $6.33$\% & $4.63$\% & $2.53$\% \\
mat & $18$ & $7.39$\% & $3.07$\% & $-3.34$\% \\
mat & $24$ & $0.90$\% & $5.25$\% & $-4.49$\% \\
mat & $30$ & $0.84$\% & $1.49$\% & $-5.57$\% \\
mat & $36$ & $0.92$\% & $-0.95$\% & $-8.47$\% \\
knap & $0.15$ & $42.86$\% & $1.56$\% & $-1.32$\% \\
knap & $0.25$ & $49.05$\% & $-3.28$\% & $-7.95$\% \\
knap & $0.35$ & $40.64$\% & $6.74$\% & $-6.84$\% \\
\midrule
\multicolumn{5}{l}{\emph{humidity, plain}}\\
mat & $12$ & $0.00$\% & $2.33$\% & $9.15$\% \\
mat & $18$ & $0.00$\% & $3.44$\% & $9.45$\% \\
mat & $24$ & $0.00$\% & $5.92$\% & $9.91$\% \\
mat & $30$ & $0.00$\% & $6.35$\% & $12.18$\% \\
mat & $36$ & $0.00$\% & $6.26$\% & $14.86$\% \\
knap & $0.15$ & $29.25$\% & $29.03$\% & $24.10$\% \\
knap & $0.25$ & $30.57$\% & $37.35$\% & $27.57$\% \\
knap & $0.35$ & $33.65$\% & $46.03$\% & $31.83$\% \\
\midrule
\multicolumn{5}{l}{\emph{humidity, maximin}}\\
mat & $12$ & $3.07$\% & $1.94$\% & $-1.26$\% \\
mat & $18$ & $3.04$\% & $4.77$\% & $4.05$\% \\
mat & $24$ & $2.80$\% & $6.72$\% & $6.77$\% \\
mat & $30$ & $1.13$\% & $7.28$\% & $8.31$\% \\
mat & $36$ & $0.94$\% & $8.20$\% & $9.67$\% \\
knap & $0.15$ & $25.07$\% & $7.50$\% & $3.76$\% \\
knap & $0.25$ & $21.50$\% & $13.78$\% & $1.25$\% \\
knap & $0.35$ & $18.52$\% & $11.70$\% & $-11.31$\% \\
\bottomrule
\end{tabular}
\caption{
Full per-budget breakdown for Table \ref{tab:table5a} (logistic regression for Intel Berkeley): upstream optimality gap for greedy, downstream accuracy gain of the B\&B design over greedy and random designs. $n{=}10$/matroid row,
$n{=}5$/knapsack row. Temperature--maximin--knapsack gaps use the best incumbent on time-limited runs.}
\label{tab:t5full}
\end{table}
\FloatBarrier

\begingroup
\section{California Housing: Setup, Full Budget Sweeps, and Gamma Regression}
\label{app:california}
\textbf{Candidate construction.} The California Housing dataset contains $20{,}640$ census block
groups. For each split (see Appendix~\ref{app:splits}), we sample $p{=}40$
rows without replacement from the training partition to form the candidate pool. The
first six housing covariates -- median income, house age, average rooms, average bedrooms,
population, and average occupancy -- are standardized using training-partition means and
standard deviations, and an intercept is appended, giving $d{=}7$. 
The selected set of candidates provides their associated data points $(a_i,y_i)$ for fitting the downstream model (ridge or Gamma regression). The fitted model is evaluated on the $2{,}000$ test rows.

\textbf{Density-cost proxy.} Because the dataset does not include land area of block groups for estimating population density, we instead
define $\rho_i$ as the sum of reported population over block groups within $0.1$ degrees
of candidate $i$'s latitude/longitude (approximately an $11$\,km neighborhood), floored
at the dataset's fifth percentile for numerical stability. 
Writing
$\iota_i=1/\rho_i$, the acquisition cost is set to
$c_i=\iota_i/\bar\iota+0.1$, where $\bar\iota$ is the candidate-pool mean.

\textbf{Groups and leakage control.} We construct two groups using  $2$-means clustering with standardized candidate features on the training data,
to be used in defining both the maximin objective ($G$) and matroid strata ($C$). Test rows are assigned to groups by the nearest group centroid. 

\textbf{Matroid quotas.} We consider total quotas $k=\sum_c r_c\in\{16,20,24,28,32\}$ under both
cap regimes described in Appendix~\ref{app:hyper}.

\textbf{Ridge regression.} Table~\ref{tab:californiaplainfull} gives the
per-budget ridge results underlying the California rows of
Table~\ref{tab:table4a}. All $130$ configurations are solved to optimality within the
$300$\,s limit.

\begin{table}[!t]
\centering\small
\begin{tabular}{llccc}
\toprule
constr. & $k$/$\beta$ & gap & greedy & random \\
\midrule
\multicolumn{5}{l}{\emph{plain objective}}\\
mat & $16$ & $0.00$\% & $0.00$\%  & $1.25$\% \\
mat & $20$ & $0.00$\% & $0.00$\%  & $1.87$\% \\
mat & $24$ & $0.05$\% & $-2.78$\% & $-0.86$\% \\
mat & $28$ & $0.04$\% & $-1.62$\% & $-1.75$\% \\
mat & $32$ & $0.01$\% & $-0.03$\% & $-0.71$\% \\
knap & $0.15$ & $9.16$\%  & $5.94$\%  & $21.30$\% \\
knap & $0.25$ & $11.24$\% & $8.13$\%  & $10.81$\% \\
knap & $0.35$ & $6.05$\%  & $-4.45$\% & $4.48$\% \\
\midrule
\multicolumn{5}{l}{\emph{maximin objective}}\\
mat & $16$ & $0.55$\% & $-3.59$\% & $2.50$\% \\
mat & $20$ & $0.56$\% & $-3.67$\% & $2.07$\% \\
mat & $24$ & $0.49$\% & $-6.82$\% & $3.40$\% \\
mat & $28$ & $0.50$\% & $-4.97$\% & $-3.47$\% \\
mat & $32$ & $0.01$\% & $-2.89$\% & $-0.71$\% \\
knap & $0.15$ & $6.28$\% & $21.32$\% & $20.49$\% \\
knap & $0.25$ & $8.71$\% & $20.94$\% & $29.11$\% \\
knap & $0.35$ & $3.88$\% & $4.27$\%  & $18.00$\% \\
\bottomrule
\end{tabular}
\caption{Full per-budget breakdown for Table \ref{tab:table4a} (ridge regression for California Housing): upstream optimality gap for greedy, downstream RMSE improvement of optimal design over greedy and random designs. 
$n{=}10$/matroid row and $n{=}5$/knapsack row.}
\label{tab:californiaplainfull}
\end{table}
\FloatBarrier

\textbf{Gamma regression.} As a second GLM downstream application beyond logistic regression,
we refit the same experiment under a Gamma regression model. House value is strictly positive and right-skewed, making
Gamma noise a natural alternative to Gaussian noise. For the canonical (inverse) link,
$\mu_i=1/(a_i^\top\theta)$, and dispersion fixed at $1$, the Fisher weight (see Appendix~\ref{app:glm}) is
$w_i(\theta_0)=\mu_i(\theta_0)^2$, with the pilot estimate obtained from $300$ training
rows disjoint from the candidate pool. For each selected design $S$, we fit a Gamma GLM (using the statsmodels package in Python) on the rows in $S$, using the same
standardized covariates and intercept as the ridge study. The RMSE of the predicted
means on the test set is reported. As with ridge regression, the maximin variants fit one model per group
and report the worst-performing group. The budgets, groups, and
five splits are the same as for ridge regression. All $130$ configurations are solved to optimality within the time limit.

\begin{table}[H]
\centering\small
\resizebox{\columnwidth}{!}{%
\begin{tabular}{lccc}
\toprule
constraint & gap (\%) & greedy gain (\%) & random gain (\%) \\
\midrule
\multicolumn{4}{l}{\emph{Plain D-opt objective}}\\
knapsack          & $3.9$\% & $-3.3\pm16.0$\% & $+28.8\pm24.4$\% \\
matroid ($G{=}2$) & $0.3$\% & $+0.8\pm5.4$\%  & $+18.8\pm14.7$\% \\
\midrule
\multicolumn{4}{l}{\emph{Maximin objective}}\\
knapsack          & $2.9$\% & $+13.6\pm30.8$\% & $+29.0\pm32.9$\% \\
matroid ($G{=}2$) & $0.1$\% & $-0.6\pm8.9$\%  & $+3.7\pm44.4$\% \\
\bottomrule
\end{tabular}
}
\caption{
 Mean upstream greedy optimality gap and downstream Gamma-regression RMSE reduction
(mean$\pm$sd) of the upstream optimal design relative to greedy and random designs on
California Housing. $n{=}15$ for knapsack and $50$ for matroid.}
\label{tab:californiagamma}
\end{table}

The Gamma results provide a second diagnostic of the upstream design. The optimal upstream design outperforms random in $14$ of $16$ individual budget or quota
settings in Table~\ref{tab:californiagammaplainfull}. Its comparison with greedy is more mixed: gains
remain positive throughout (Maximin+Knap) instances, but diminish or reverse in several plain-knapsack settings.
As noted in the scope and limitations discussion of Section~\ref{sec:real}, these mixed downstream gains suggest imperfect alignment between the D-optimal design criterion and the Gamma regression model, and point to further research opportunities -- for example, why does the downstream gain reverse in plain-knapsack settings but not in maximin-knapsack settings?

\begin{table}[H]
\centering\small
\begin{tabular}{llccc}
\toprule
constr. & $k$/$\beta$ & gap & greedy & random \\
\midrule
\multicolumn{5}{l}{\emph{plain objective}}\\
mat & $16$ & $0.50$\% & $0.29$\%  & $28.96$\% \\
mat & $20$ & $0.45$\% & $1.80$\%  & $23.47$\% \\
mat & $24$ & $0.49$\% & $1.51$\%  & $20.59$\% \\
mat & $28$ & $0.12$\% & $2.62$\%  & $14.69$\% \\
mat & $32$ & $0.00$\% & $-1.99$\% & $6.40$\% \\
knap & $0.15$ & $4.91$\% & $-0.28$\%  & $37.48$\% \\
knap & $0.25$ & $2.48$\% & $-0.57$\%  & $27.37$\% \\
knap & $0.35$ & $4.23$\% & $-8.98$\%  & $21.51$\% \\
\midrule
\multicolumn{5}{l}{\emph{maximin objective}}\\
mat & $16$ & $0.12$\% & $-6.30$\% & $-1.96$\% \\
mat & $20$ & $0.13$\% & $0.00$\%  & $12.53$\% \\
mat & $24$ & $0.13$\% & $-0.45$\% & $9.82$\% \\
mat & $28$ & $0.00$\% & $-1.53$\% & $-11.42$\% \\
mat & $32$ & $0.01$\% & $5.28$\%  & $9.64$\% \\
knap & $0.15$ & $3.59$\% & $9.68$\%  & $28.51$\% \\
knap & $0.25$ & $2.64$\% & $16.49$\% & $25.41$\% \\
knap & $0.35$ & $2.54$\% & $14.52$\% & $33.22$\% \\
\bottomrule
\end{tabular}
\caption{
Full per-budget breakdown for Table \ref{tab:californiagamma} (Gamma regression for California Housing): upstream optimality gap for greedy, downstream RMSE improvement of optimal design over greedy and random designs.
$n{=}10$/matroid row and $n{=}5$/knapsack row.}
\label{tab:californiagammaplainfull}
\end{table}
\FloatBarrier
\endgroup

\section{Other Hyperparameters}\label{app:hyper}
The ridge regression models minimize
the total regularized loss $\|Y_S-X_S\Theta\|_F^2+\lambda\|\Theta\|_F^2$, without dividing the loss by $|S|$.
We fix $\lambda$ for each dataset rather than tuning it.
For the Intel dataset, each model regresses the centered (temperature and humidity) readings in a region (the whole
network under the plain objective) on those of the selected sensors over $38{,}807$ training epochs. With a high number of observations per
coefficient, we set $\lambda=10^{-6}$, which only guards against near-collinear sensors.
For the California dataset, each model is fit on at most $p{=}40$ selected rows. We set
$\lambda=1$, which equals the prior precision $\varepsilon$ in $M(S)$ (with $\sigma_i^2=1$). This ensures that the
ridge estimate is the posterior mean under the same Bayesian linear model whose posterior
covariance is minimized by the D-optimal design.

For the convex relaxation baseline (iii), we run a Frank--Wolfe algorithm for the continuous knapsack relaxation with a maximum iteration limit of $3{,}000$, step size of
$2/(t+2)$, and a dual-gap tolerance of $10^{-7}$. To round the fractional solution $z^*$ to a feasible design, we sort the candidates in decreasing order of $z_i^*$ and add each one whose
cost fits within the remaining budget incrementally.

Besides the settings above, the remaining parameter settings are summarized as follows. The
knapsack budgets $B$ are set as a
fraction of total cost, $B=\beta\sum_i c_i$. Matroid per-stratum caps $r_c$ follow one of two
regimes given the total quota $k$ and $C$ strata: \emph{balanced} divides $k$ as evenly as
possible across strata ($\lfloor k/C\rfloor$ or $\lceil k/C\rceil$ each), while \emph{skewed}
assigns one designated stratum a minimal cap of $1$, with the remaining $C-1$ strata each
starting from a base of $\lfloor k/(2C-1)\rfloor$ and absorbing the remainder. In both regimes,
a cap that exceeds the size of its stratum is reduced to that size, and the excess is
reallocated to strata with spare capacity.

\section{Additional Results: D-Efficiency, Search Effort, and Per-Split Metrics}\label{app:extra}
\textbf{D-efficiency.} The optimality gaps in the main text are relative gaps in the
log-determinant objective. Tables~\ref{tab:deff-synth} and~\ref{tab:deff-down} also report
greedy's D-efficiency relative to the optimal design,
$\big(\det M(S_{\rm greedy})/\det M(S^*)\big)^{1/d}=\exp\!\big(-(f^*-f_{\rm greedy})/d\big)$,
which, unlike the relative gap, does not depend on the size of $f^*$ and equals $1$ when greedy
is optimal. For
the maximin objective, which is already per dimension, it is
$\exp\!\big(-(F_{\rm mm}^*-F_{\rm mm}^{\rm greedy})\big)$; the downstream runs use the
per-dimension objective for every variant. (Cost) is omitted because its objective subtracts the
design cost. On Intel Berkeley, greedy's D-efficiency is at least $0.99$ in every row, even where
the log-determinant gap is large. The selected sensors add little information relative to the
prior precision $\varepsilon I$ (the optimal per-dimension log-determinant is at most about
$0.19$), so differences between designs are small on this scale, and the log-determinant gap and
the downstream metrics are the more informative measures there.

\textbf{Search effort.} Table~\ref{tab:effort} reports the number of nodes and the solve time of
our B\&B for each synthetic regime of Tables~\ref{tab:regimes} and~\ref{tab:solver}, as mean
$\pm$ sd over all runs. Runs that reach the time limit are counted at the limit, with the nodes
explored up to that point, so these averages differ from the averages over certified runs in
Table~\ref{tab:solver}. Figure~\ref{fig:scaling} shows the distribution of solve times.

\textbf{Per-split metrics.} Tables~\ref{tab:split-ridge} and~\ref{tab:split-logistic} report the
absolute test metrics behind Tables~\ref{tab:table4a} and~\ref{tab:table5a} for each split,
averaged over the budgets and quota regimes within the split. The metric is the test RMSE in
Table~\ref{tab:split-ridge} (in $^\circ$C for temperature, percentage points for humidity, and
units of \$100{,}000 for California house value; worst group under maximin) and the test
classification error in percent in Table~\ref{tab:split-logistic}. The random baseline averages
five random feasible designs.

\begin{table}[!t]
\centering\small
\resizebox{\columnwidth}{!}{%
\begin{tabular}{lccc}
\toprule
regime & certified & gap (\%) & D-efficiency \\
\midrule
\multicolumn{4}{l}{\emph{Synthetic, small ($p{=}18$--$30$, $d{=}8$--$12$)}}\\
(Card) & $12/12$ & $0.38$ / $0.05$ & $0.993$ / $0.999$ \\
(Knap) & $8/8$ & $15.3$ / $8.3$ & $0.786$ / $0.900$ \\
(Maximin) & $8/8$ & $15.7$ / $7.1$ & $0.729$ / $0.871$ \\
\midrule
\multicolumn{4}{l}{\emph{Synthetic, matroid-constrained}}\\
(Mat), $p{=}18$--$30$ & $40/40$ & $2.3$ / $0.24$ & $0.995$ / $1.000$ \\
(Mat+Maximin), $p{=}60$ & $38/40$ & $51.3$ / $5.8$ & $0.352$ / $0.918$ \\
\midrule
\multicolumn{4}{l}{\emph{Synthetic, large ($p,d{=}60$--$80$)}}\\
(Card) & $18/18$ & $2.9$ / $0.60$ & $0.998$ / $0.999$ \\
(Knap) & $33/36$ & $25.2$ / $13.8$ & $0.802$ / $0.924$ \\
(Maximin) & $15/18$ & $6.5$ / $3.8$ & $0.879$ / $0.965$ \\
\bottomrule
\end{tabular}
}
\caption{Greedy's optimality gap and D-efficiency on the synthetic regimes, worst / average over
certified runs.}
\label{tab:deff-synth}
\end{table}

\begin{table}[!t]
\centering\small
\resizebox{\columnwidth}{!}{%
\begin{tabular}{llccc}
\toprule
dataset/target & objective, constraint & gap (\%) & D-eff.\ mean & D-eff.\ min \\
\midrule
\multicolumn{5}{l}{\emph{Table~\ref{tab:table4a}, ridge}}\\
temperature & plain, knapsack & $6.4$ & $0.9969$ & $0.9949$ \\
temperature & plain, matroid & $0.01$ & $1.0000$ & $0.9998$ \\
temperature & maximin, knapsack & $27.8^{\dagger}$ & $0.9989$ & $0.9970$ \\
temperature & maximin, matroid & $3.1$ & $0.9998$ & $0.9968$ \\
humidity & plain, knapsack & $9.5$ & $0.9965$ & $0.9955$ \\
humidity & plain, matroid & $0.01$ & $1.0000$ & $0.9998$ \\
humidity & maximin, knapsack & $13.4$ & $0.9999$ & $0.9997$ \\
humidity & maximin, matroid & $1.5$ & $1.0000$ & $0.9997$ \\
CA house value & plain, knapsack & $8.8$ & $0.8336$ & $0.4905$ \\
CA house value & plain, matroid & $0.02$ & $0.9996$ & $0.9918$ \\
CA house value & maximin, knapsack & $6.3$ & $0.9355$ & $0.8034$ \\
CA house value & maximin, matroid & $0.42$ & $0.9960$ & $0.9547$ \\
\midrule
\multicolumn{5}{l}{\emph{Table~\ref{tab:table5a}, logistic}}\\
temperature & plain, knapsack & $20.8$ & $0.9987$ & $0.9974$ \\
temperature & plain, matroid & $0.00$ & $1.0000$ & $1.0000$ \\
temperature & maximin, knapsack & $44.2^{\dagger}$ & $0.9998$ & $0.9996$ \\
temperature & maximin, matroid & $3.3$ & $1.0000$ & $0.9999$ \\
humidity & plain, knapsack & $31.2$ & $0.9988$ & $0.9979$ \\
humidity & plain, matroid & $0.00$ & $1.0000$ & $1.0000$ \\
humidity & maximin, knapsack & $21.7$ & $1.0000$ & $0.9999$ \\
humidity & maximin, matroid & $2.2$ & $1.0000$ & $1.0000$ \\
\midrule
\multicolumn{5}{l}{\emph{Table~\ref{tab:californiagamma}, Gamma}}\\
CA house value & plain, knapsack & $3.9$ & $0.8885$ & $0.6384$ \\
CA house value & plain, matroid & $0.31$ & $0.9916$ & $0.8721$ \\
CA house value & maximin, knapsack & $2.9$ & $0.9608$ & $0.8753$ \\
CA house value & maximin, matroid & $0.08$ & $0.9991$ & $0.9855$ \\
\bottomrule
\end{tabular}
}
\caption{Greedy's mean optimality gap, as in Tables~\ref{tab:table4a}, \ref{tab:table5a}
and~\ref{tab:californiagamma}, with greedy's mean and minimum D-efficiency over all runs.
$^\dagger$The gap is a lower bound on runs that hit the time limit.}
\label{tab:deff-down}
\end{table}

\begin{table}[!t]
\centering\small
\resizebox{\columnwidth}{!}{%
\begin{tabular}{lccc}
\toprule
regime & $n$ & nodes & time \\
\midrule
\multicolumn{4}{l}{\emph{Synthetic, small ($p{=}18$--$30$, $d{=}8$--$12$)}}\\
(Card) & $12$ & $102$ $\pm$ $114$ & $0.53$ $\pm$ $0.45$\,ms \\
(Knap) & $8$ & $1{,}161$ $\pm$ $1{,}683$ & $2.81$ $\pm$ $4.41$\,ms \\
(Cost) & $21$ & $26$ $\pm$ $25$ & $0.13$ $\pm$ $0.09$\,ms \\
(Maximin) & $8$ & $3{,}127$ $\pm$ $5{,}655$ & $19.66$ $\pm$ $34.90$\,ms \\
\midrule
\multicolumn{4}{l}{\emph{Synthetic, matroid-constrained}}\\
(Mat), $p{=}18$--$30$ & $40$ & $1{,}138$ $\pm$ $830$ & $3.26$ $\pm$ $2.18$\,ms \\
(Mat+Maximin), $p{=}60$ & $40$ & $2.6{\times}10^{6}$ $\pm$ $4.0{\times}10^{6}$ & $27.2$ $\pm$ $37.6$\,s \\
\midrule
\multicolumn{4}{l}{\emph{Synthetic, large ($p,d{=}60$--$80$)}}\\
(Card) & $18$ & $26{,}876$ $\pm$ $35{,}285$ & $0.4$ $\pm$ $0.6$\,s \\
(Knap) & $36$ & $6.4{\times}10^{6}$ $\pm$ $1.4{\times}10^{7}$ & $78.5$ $\pm$ $164$\,s \\
(Cost) & $18$ & $236$ $\pm$ $315$ & $7.24$ $\pm$ $6.45$\,ms \\
(Maximin) & $18$ & $6.2{\times}10^{6}$ $\pm$ $5.2{\times}10^{6}$ & $211$ $\pm$ $185$\,s \\
\bottomrule
\end{tabular}
}
\caption{Search effort of our B\&B per synthetic regime: nodes and solve time, mean $\pm$ sd over
all runs (runs that hit the time limit are counted at the limit).}
\label{tab:effort}
\end{table}

\begin{table}[!t]
\centering\small
\resizebox{\columnwidth}{!}{%
\begin{tabular}{llccccc}
\toprule
 & & \multicolumn{5}{c}{split} \\
\cmidrule(lr){3-7}
row & design & 0 & 1 & 2 & 3 & 4 \\
\midrule
Temp. plain knap & B\&B & $1.99$ & $2.03$ & $2.43$ & $2.96$ & $2.77$ \\
 & greedy & $2.39$ & $2.30$ & $2.29$ & $3.06$ & $2.86$ \\
 & random & $2.22$ & $2.23$ & $2.67$ & $3.06$ & $2.76$ \\
\addlinespace[2pt]
Temp. plain mat & B\&B & $1.33$ & $1.16$ & $1.32$ & $2.73$ & $2.16$ \\
 & greedy & $1.33$ & $1.18$ & $1.53$ & $2.73$ & $2.16$ \\
 & random & $2.01$ & $1.91$ & $2.10$ & $2.95$ & $2.58$ \\
\addlinespace[2pt]
Temp. maximin knap & B\&B & $3.71$ & $2.80$ & $3.04$ & $5.52$ & $3.45$ \\
 & greedy & $3.75$ & $3.34$ & $4.61$ & $5.84$ & $4.22$ \\
 & random & $3.28$ & $3.50$ & $4.13$ & $5.82$ & $4.53$ \\
\addlinespace[2pt]
Temp. maximin mat & B\&B & $3.52$ & $2.59$ & $1.72$ & $5.33$ & $3.48$ \\
 & greedy & $3.51$ & $2.64$ & $2.53$ & $5.33$ & $3.48$ \\
 & random & $2.92$ & $2.99$ & $3.26$ & $5.57$ & $4.08$ \\
\addlinespace[2pt]
Humid. plain knap & B\&B & $3.84$ & $4.58$ & $5.03$ & $5.29$ & $8.47$ \\
 & greedy & $4.27$ & $4.96$ & $5.50$ & $5.37$ & $9.34$ \\
 & random & $3.68$ & $4.57$ & $4.95$ & $5.29$ & $8.72$ \\
\addlinespace[2pt]
Humid. plain mat & B\&B & $3.16$ & $2.91$ & $3.02$ & $5.03$ & $4.49$ \\
 & greedy & $3.17$ & $2.94$ & $3.17$ & $5.03$ & $4.49$ \\
 & random & $3.36$ & $3.91$ & $3.97$ & $5.16$ & $6.98$ \\
\addlinespace[2pt]
Humid. maximin knap & B\&B & $4.82$ & $4.39$ & $5.60$ & $12.83$ & $12.91$ \\
 & greedy & $5.29$ & $4.08$ & $4.62$ & $12.83$ & $11.87$ \\
 & random & $4.99$ & $5.66$ & $6.38$ & $12.96$ & $12.59$ \\
\addlinespace[2pt]
Humid. maximin mat & B\&B & $4.14$ & $3.84$ & $4.17$ & $12.83$ & $3.67$ \\
 & greedy & $4.15$ & $3.97$ & $3.90$ & $12.83$ & $7.06$ \\
 & random & $4.45$ & $5.42$ & $5.32$ & $12.93$ & $9.81$ \\
\addlinespace[2pt]
CA plain knap & B\&B & $0.824$ & $0.852$ & $1.044$ & $0.891$ & $1.032$ \\
 & greedy & $0.837$ & $1.172$ & $0.950$ & $0.926$ & $1.006$ \\
 & random & $1.015$ & $1.057$ & $1.041$ & $0.975$ & $1.291$ \\
\addlinespace[2pt]
CA plain mat & B\&B & $0.827$ & $0.875$ & $0.991$ & $0.928$ & $1.189$ \\
 & greedy & $0.818$ & $0.875$ & $0.983$ & $0.909$ & $1.188$ \\
 & random & $0.880$ & $0.863$ & $0.981$ & $0.896$ & $1.189$ \\
\addlinespace[2pt]
CA maximin knap & B\&B & $0.950$ & $0.958$ & $0.991$ & $1.044$ & $1.157$ \\
 & greedy & $1.044$ & $1.235$ & $1.474$ & $1.164$ & $1.284$ \\
 & random & $1.374$ & $1.244$ & $1.236$ & $1.185$ & $1.636$ \\
\addlinespace[2pt]
CA maximin mat & B\&B & $1.253$ & $1.555$ & $1.103$ & $1.340$ & $1.684$ \\
 & greedy & $1.264$ & $1.515$ & $1.099$ & $1.343$ & $1.401$ \\
 & random & $1.426$ & $1.413$ & $1.281$ & $1.195$ & $1.609$ \\
\bottomrule
\end{tabular}
}
\caption{Test RMSE per split for the rows of Table~\ref{tab:table4a}, averaged over the budgets
and quota regimes within each split.}
\label{tab:split-ridge}
\end{table}

\begin{table}[!t]
\centering\small
\resizebox{\columnwidth}{!}{%
\begin{tabular}{llccccc}
\toprule
 & & \multicolumn{5}{c}{split} \\
\cmidrule(lr){3-7}
row & design & 0 & 1 & 2 & 3 & 4 \\
\midrule
Temp. plain knap & B\&B & $12.1$ & $12.8$ & $13.9$ & $15.1$ & $21.4$ \\
 & greedy & $18.4$ & $18.6$ & $17.1$ & $18.4$ & $21.2$ \\
 & random & $15.7$ & $16.2$ & $16.2$ & $17.6$ & $21.3$ \\
\addlinespace[2pt]
Temp. plain mat & B\&B & $14.0$ & $14.4$ & $14.6$ & $16.1$ & $17.8$ \\
 & greedy & $14.0$ & $14.5$ & $14.6$ & $16.1$ & $17.8$ \\
 & random & $14.0$ & $14.1$ & $15.5$ & $17.6$ & $19.6$ \\
\addlinespace[2pt]
Temp. maximin knap & B\&B & $25.3$ & $20.0$ & $23.2$ & $28.2$ & $36.2$ \\
 & greedy & $25.5$ & $26.8$ & $23.2$ & $29.0$ & $30.2$ \\
 & random & $21.8$ & $22.2$ & $22.1$ & $26.9$ & $32.6$ \\
\addlinespace[2pt]
Temp. maximin mat & B\&B & $21.0$ & $20.4$ & $22.4$ & $22.7$ & $29.0$ \\
 & greedy & $21.0$ & $21.0$ & $22.1$ & $25.8$ & $29.1$ \\
 & random & $19.5$ & $19.4$ & $21.2$ & $23.8$ & $27.5$ \\
\addlinespace[2pt]
Humid. plain knap & B\&B & $13.1$ & $11.1$ & $12.2$ & $12.0$ & $16.3$ \\
 & greedy & $19.9$ & $17.0$ & $19.6$ & $19.0$ & $28.5$ \\
 & random & $17.0$ & $16.8$ & $18.3$ & $14.8$ & $22.8$ \\
\addlinespace[2pt]
Humid. plain mat & B\&B & $13.9$ & $11.8$ & $13.5$ & $12.9$ & $15.7$ \\
 & greedy & $14.0$ & $12.7$ & $14.2$ & $12.9$ & $17.4$ \\
 & random & $14.5$ & $14.1$ & $15.4$ & $13.8$ & $18.5$ \\
\addlinespace[2pt]
Humid. maximin knap & B\&B & $25.9$ & $17.4$ & $21.1$ & $21.7$ & $38.5$ \\
 & greedy & $31.0$ & $21.1$ & $25.0$ & $23.7$ & $37.8$ \\
 & random & $23.0$ & $19.9$ & $24.3$ & $21.2$ & $32.8$ \\
\addlinespace[2pt]
Humid. maximin mat & B\&B & $22.5$ & $18.6$ & $19.7$ & $19.5$ & $23.8$ \\
 & greedy & $22.4$ & $20.3$ & $21.3$ & $19.5$ & $27.6$ \\
 & random & $22.3$ & $20.4$ & $21.9$ & $19.1$ & $26.3$ \\
\bottomrule
\end{tabular}
}
\caption{Test classification error (\%) per split for the rows of Table~\ref{tab:table5a},
averaged over the budgets and quota regimes within each split.}
\label{tab:split-logistic}
\end{table}
\FloatBarrier

\end{document}